\documentclass[11pt]{article}
\usepackage[preprint]{acl}
\usepackage{times}
\usepackage[T1]{fontenc}
\usepackage{microtype}
\usepackage{amsmath,amssymb,booktabs,graphicx}

\title{Slower Where It Counts:\\
Layer-Selective FlashAttention Under a Fixed Time Budget}
\newcommand{\contactemail}[1]{\href{mailto:#1}{\textcolor{black}{#1}}}
\author{%
\normalfont\small
\begin{tabular}[t]{@{}c@{}}
{\normalsize\bfseries
Chongyi Wang$^{1,*}$\enspace
Jiarui Zhu$^{2,*}$\enspace
Changyu Liu$^{3}$\enspace
Hao Zhou$^{4}$\enspace
Jianshan Yang$^{5,6,\dagger}$\enspace
Jian Huang$^{1,\ddagger}$}\\[3pt]
$^{1}$Shanghai University \quad $^{2}$Guangzhou Institutes of Biomedicine and Health, Chinese Academy of Sciences\\
$^{3}$University of Missouri--Kansas City \quad $^{4}$Nanjing University of Information Science \& Technology\\
$^{5}$School of Mechanical Engineering, Zhejiang University of Water Resources and Electric Power\\
$^{6}$Zhejiang Engineering Research Center of Advanced Water Conservancy Equipment,\\
Zhejiang University of Water Resources and Electric Power, Hangzhou 310018, China\\[2pt]
$^{*}$These authors contributed equally as co-first authors.\\
$^{\dagger}$Corresponding author (\contactemail{yangjsh@zuwe.edu.cn})\qquad
$^{\ddagger}$Primary corresponding author (\contactemail{huangj@shu.edu.cn})
\end{tabular}}

\hypersetup{
  pdftitle={Slower Where It Counts: Layer-Selective FlashAttention Under a Fixed Time Budget},
  pdfauthor={Chongyi Wang, Jiarui Zhu, Changyu Liu, Hao Zhou, Jianshan Yang, Jian Huang}
}
\begin{document}
\maketitle
\begin{abstract}
In bfloat16 training, FlashAttention processes more tokens per
second than PyTorch's Math backend, but Math's gradients can align
more closely with a full-precision (FP32) reference.
Even when FlashAttention yields lower validation loss than Math
in a fixed time, it need not be the best choice for every layer.
On Pythia-410M, using Math in just the final three layers
beat both uniform backends in the same time. On SmolLM2-360M,
the same switch cost nearly as many updates but raised loss
relative to FlashAttention. Local gradient errors inside
attention were a poor guide to which checkpoints would
benefit. Across twelve checkpoints, the five with the
highest absolute attention scores before softmax showed the
largest loss increases under FlashAttention at equal update
counts. Lowering those scores in Pythia-410M's final three
layers nearly closed the gap between backends in full-model
gradient alignment with FP32. We use gradient alignment
to identify the layers on Pythia-410M and to set a peak-score
cutoff for reusing that placement on new checkpoints. With
the Phi family excluded from calibration, a single forward
scan recommended switching Phi-2's final three layers.
At matched time, even the worst mixed run on Phi-2 beat
the best with either backend alone, both in full-model
training and in low-rank adaptation.
\end{abstract}

\begin{figure*}[t]
\centering
\includegraphics[width=\textwidth]{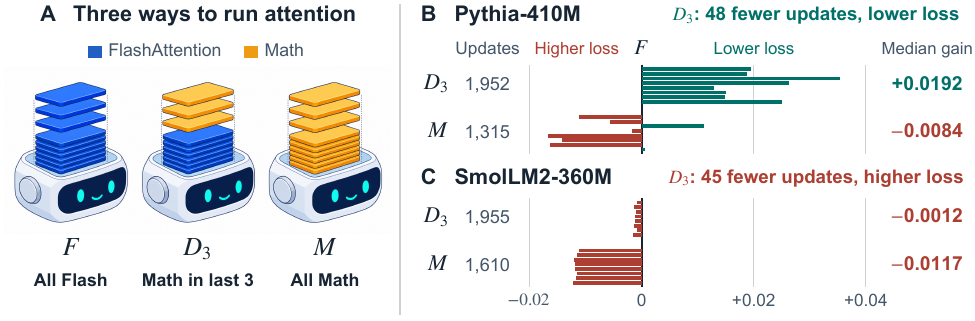}
\caption{Nearly the same cost, opposite effects.
At matched time, switching the final three layers lowered loss
on all eight data orders for Pythia-410M and raised it on all eight
for SmolLM2-360M.
(A) Math (gold) runs in no layers ($F$), the final three ($D_3$) or
all layers ($M$), with FlashAttention (blue) elsewhere.
(B, C) Each bar gives one order's loss reduction relative to $F$
(nats/token) in the time $F$ took for 2,000 updates on TinyStories
(Table~\ref{tab:short}).}
\label{fig:opening}
\end{figure*}

\section{Introduction}
\label{sec:intro}

Suppose we train two copies of a language model for the same
time, one with FlashAttention and one with PyTorch's Math
backend. In bfloat16, FlashAttention completes more updates,
while Math can follow the full-precision (FP32) gradient
more closely. Comparing validation losses tells us which
advantage matters more, but the comparison already assumes
that every layer should use the same backend.

On Pythia-410M we tried a third option: Math in the final
three attention layers and FlashAttention in the other 21.
We continued training on TinyStories~\citep{eldan2023tinystories},
tuning learning rates separately. Across eight orderings of
the training text, FlashAttention usually beat Math at
matched time. Yet every run with the mixture beat every
run with either backend alone (Figure~\ref{fig:opening}).

Slowing down one layer leaves fewer updates for every layer.
On Pythia-410M, switching three layers cost 48 updates out
of 2,000. On SmolLM2-360M, it cost 45 but raised loss on
every order. We use each run's learning curve to measure
what those updates were worth.

\noindent\textbf{RQ1. When do faster updates pay off?}\par
\noindent\emph{Takeaway 1.} \textbf{When Math's lead at equal
updates is smaller than the cost of the updates it misses.}
After 2,000 updates on Pythia-410M, Math led by nearly
the same amount on two GPUs. FlashAttention usually
overtook Math on the A100 but never on the RTX~4090.

\noindent\textbf{RQ2. What predicts sensitivity?}\par
\noindent\emph{Takeaway 2.} \textbf{Peak attention scores
flag sensitive checkpoints before training.} Across twelve
checkpoints, the five highest absolute scores before softmax
identified the five largest loss increases under FlashAttention
at equal updates. Local errors inside attention misranked checkpoints.

\noindent\textbf{RQ3. Which layers should use Math?}\par
\noindent\emph{Takeaway 3.} \textbf{We switch the final three
layers if the peak exceeds a cutoff. Otherwise we keep
FlashAttention throughout.} Gradients locate the layers
on Pythia-410M and calibrate the cutoff across families.
In a replay on seven checkpoints, one forward scan per
checkpoint selected the best of the three configurations in
48 of 56 matched-time comparisons before scan costs.
Even choosing the better uniform backend per order in
hindsight did so only 28 times.

\section{Related Work}
\label{sec:related}

FlashAttention reduces memory traffic and improves parallelism
without approximating attention~\citep{dao2022flashattention,dao2024flashattention2}.
In finite precision, reordering operations changes how rounding
errors accumulate~\citep{golden2024flash}. \citet{qiu2026lowprecision}
show how biased rounding can interact with low-rank representations
to destabilize training. In a FlashAttention-3 run,
\citet{chen2026brokensymmetry} traced most of the excess gradient
norm to two layers. At a frozen checkpoint, recomputing just their
attention backward passes in FP32 cut the model gradient norm
more than a hundredfold. They also tested their correction, GProj,
in pretraining. We keep both kernels unchanged and ask when
the gain from switching a few layers justifies processing
fewer tokens.

CoMP selects numerical formats for individual operators based on
convergence and speed~\citep{dai2025comp}. For inference,
\citet{anthony2026zyfa} study the cost and accuracy of keeping
selected heads or layers in BF16 while running the rest in FP8.
Under a fixed bfloat16 training policy, the choice between
two implementations of the same operator can differ across
layers with identical tensor shapes and across checkpoints
of the same architecture.

MLPerf measures time to reach a quality target~\citep{mattson2020mlperf}.
Following \citet{geiping2023cramming}, we fix the time and measure
the quality reached. We use each configuration's learning curve
to value the updates it gives up and charge for any checks
required to choose a backend in the same time budget.

\section{Method and Experimental Design}
\label{sec:design}

\subsection{The Value of the Missing Updates}

On Pythia-410M, the three-layer mixture completed 1,952
updates in the time budget for 2,000 with FlashAttention.
Evaluating the mixture at both points on its own learning
curve tells us what those 48 updates were worth.
We write $F$ for FlashAttention throughout, $M$ for
Math throughout and $D_k$ for Math in the final $k$ attention
layers with FlashAttention elsewhere. Each layer keeps its
backend throughout training under bfloat16 mixed precision.

Let $L_b(n)$ be validation loss after $n$ updates of
configuration $b$. If the budget for $N$ updates of $F$ buys
$n_b$ updates of $b$, then for each checkpoint and data order:
\begin{equation}
\label{eq:gain}
\begin{aligned}
\underbrace{L_F(N)-L_b(n_b)}_{\text{Gain at matched time}}
&=\underbrace{[L_F(N)-L_b(N)]}_{\text{Gain at equal updates}}\\
&\quad-\underbrace{[L_b(n_b)-L_b(N)]}_{\text{Cost of fewer updates}}.
\end{aligned}
\end{equation}
Switching pays when the gain on the same tokens (the first
term) exceeds the cost of the missed updates on $b$'s own
learning curve (the second). Subtracting
Eq.~\eqref{eq:gain} for $D_3$ from that for $D_4$ gives
the corresponding gain and cost of a fourth Math layer.

To match training time, we measure seconds per update $t_b$
for each configuration on the same GPU model before training.
These measurements fix the budget $B$ and stopping points:
\begin{equation}
\label{eq:budget}
B=N t_F,\qquad n_b=\left\lfloor B/t_b\right\rfloor.
\end{equation}
We evaluate at both $n_b$ and $N$ and check the calibration
against recorded update times, excluding loading, evaluation
and checkpointing. When we charge for choosing a backend,
we time the required scans and gradient checks with the model
in memory. If they take $c$ seconds and $r$ runs share the
decision, the budget in Eq.~\eqref{eq:budget} becomes $B-c/r$.

\begin{table*}[t]
\begin{minipage}[t]{\columnwidth}
\newcommand{\shortrows}{%
Pythia & $D_3$ & 48 & $+$0.0199 & $+$0.0003 & $+$0.0192 \\
 & $M$ & 685 & $+$0.0189 & $+$0.0288 & $-$0.0084 \\
\addlinespace[2pt]
SmolLM2 & $D_3$ & 45 & $\approx 0$ & $+$0.0012 & $-$0.0012 \\
 & $M$ & 390 & $\approx 0$ & $+$0.0117 & $-$0.0117 \\
}

\centering
\footnotesize
\setlength{\tabcolsep}{1.6pt}
\begin{tabular*}{\columnwidth}{@{\extracolsep{\fill}}llrrrr@{}}
\toprule
 & & & Gain at & Cost of & Gain at\\
 & & Updates & equal & fewer & matched\\
Model & $b$ & missed & updates & updates & time\\
\midrule
\shortrows
\bottomrule
\end{tabular*}
\caption{On Pythia-410M, $D_3$ kept the gain of $M$ at
a fraction of the cost. TinyStories, A100, $N{=}2{,}000$.
Positive gains favor $b$ over $F$.
Medians over eight pairs need not add up (nats/token;
$\approx 0$ if magnitude $<0.00005$). Tuned Pythia-410M rates:
$10^{-5}$ for $F,D_3$, $1.73\times10^{-5}$ for $M$.
SmolLM2-360M used $10^{-5}$ throughout.}
\label{tab:short}
\end{minipage}%
\hfill
\begin{minipage}[t]{\columnwidth}
\newcommand{\longrows}{%
2,000 & $D_3$ & 48--50 & $+$0.0183 & $+$0.0007 & $+$0.0173 \\
 & $M$ & 669 & $+$0.0212 & $+$0.0289 & $-$0.0066 \\
\addlinespace[2pt]
20,000 & $D_3$ & 479--495 & $+$0.0059 & $+$0.0021 & $+$0.0044 \\
 & $M$ & 6,683 & $+$0.0075 & $+$0.0280 & $-$0.0199 \\
}

\centering
\footnotesize
\setlength{\tabcolsep}{1.6pt}
\begin{tabular*}{\columnwidth}{@{\extracolsep{\fill}}llrrrr@{}}
\toprule
 & & & Gain at & Cost of & Gain at\\
 & & Updates & equal & fewer & matched\\
$N$ & $b$ & missed & updates & updates & time\\
\midrule
\longrows
\bottomrule
\end{tabular*}
\caption{Math's lead at equal updates shrinks, but
the cost of its missed updates barely changes.
Pythia-410M on TinyStories at a shared $10^{-5}$.
Both budgets use the same eight new data orders and 1,024
validation blocks. Positive median gains favor $b$ over $F$
(nats/token). Ranges reflect separate calibrations on two
A100s (Appendix~\ref{app:timing}).}
\label{tab:long}
\end{minipage}
\end{table*}

\subsection{Choosing Backends Before Training}
\label{sec:prescan}

For a new checkpoint, one forward scan chooses between $F$
and $D_3$. Gradients serve two purposes in developing this
rule: locating the layers on Pythia-410M and calibrating
the scan across model families. For each of 60 checkpoints,
we measure how closely the full-model gradient under $b$
aligns with that of FP32 Math. Concatenating gradients
over the same input batches gives vectors $g_b$ and $g_*$
for the configuration and reference, respectively:
\begin{equation}
\label{eq:alignment}
C_b=\frac{\langle g_b,g_*\rangle}{\|g_b\|_2\|g_*\|_2},
\qquad G=C_M-C_F.
\end{equation}
A positive gap $G$ means that Math's gradient points closer
to the FP32 direction than FlashAttention's.

To locate the layers on the original Pythia-410M, we replaced
Math with FlashAttention in one layer at a time, keeping Math
everywhere else. We ranked layers by the resulting drop
in alignment. Starting from $F$, we then restored Math in
that order, largest drop first, and recomputed the full
gradient after each change. Alignment first reached the target set before the
search, $C_M-0.02$, with Math in the final three layers.

To reuse this placement without a new gradient search, we
scan for the largest absolute attention score before softmax
over all layers, heads and causally visible token pairs.
Of the 60 checkpoints, 55 have both scores and gradient
measurements. We exclude the target family and take the
highest peak among the remaining checkpoints with $G<0.10$
as the cutoff. If the new checkpoint's peak exceeds it, the
rule selects $D_3$; otherwise it keeps $F$ (Section~\ref{sec:choice}).

\subsection{Paired Training and Evaluation}

Of the 55 checkpoints with both measurements, we continued
training 12 on TinyStories. Seven had matched-time runs for
$F$, $M$ and $D_3$ at a shared learning rate and entered the
replay. On four additional checkpoints we recorded the
scan's decisions before measuring gradients. The Pythia-410M
variants include a checkpoint pretrained on deduplicated text
and independent PolyPythias runs. We also compare the original
and deduplicated checkpoints on WikiText-103~\citep{merity2017pointer}.

A PolyPythias seed identifies a pretraining run, whereas a data order
specifies the sequence of blocks during continued training.
Paired runs share starting weights and data order, with four
blocks of 1,024 tokens per AdamW update. Our default budget
is 2,000 updates of $F$, extended to 20,000 on the original
Pythia-410M. A constant learning rate of $10^{-5}$ isolates
the effect of changing backends. We also tune rates separately
for each configuration on the original Pythia-410M, GPT-2,
SmolLM2-360M and Qwen2.5-0.5B, and for low-rank adaptation
of Phi-2 (Section~\ref{sec:transfer}).

All configurations use the same held-out blocks and Math
evaluator for next-token loss in nats per token. FP32 Math
scores 1,024 blocks for the main full-model comparisons
and 256 for adapters (Appendices~\ref{app:timing} and~\ref{app:adapter-confirm}).
To compare layer placements, we measure the share of Math's
equal-update advantage recovered by $b$,
$R_b=[L_F(N)-L_b(N)]/[L_F(N)-L_M(N)]$.
For the main comparisons, we compute differences, recovery
fractions and Eq.~\eqref{eq:gain} terms within each pair
before taking medians over eight data orders.
Appendix~\ref{app:timing} gives intervals, exact two-sided
sign tests and multiple-comparison corrections.

\begin{figure*}[t]
\centering
\includegraphics[width=\textwidth]{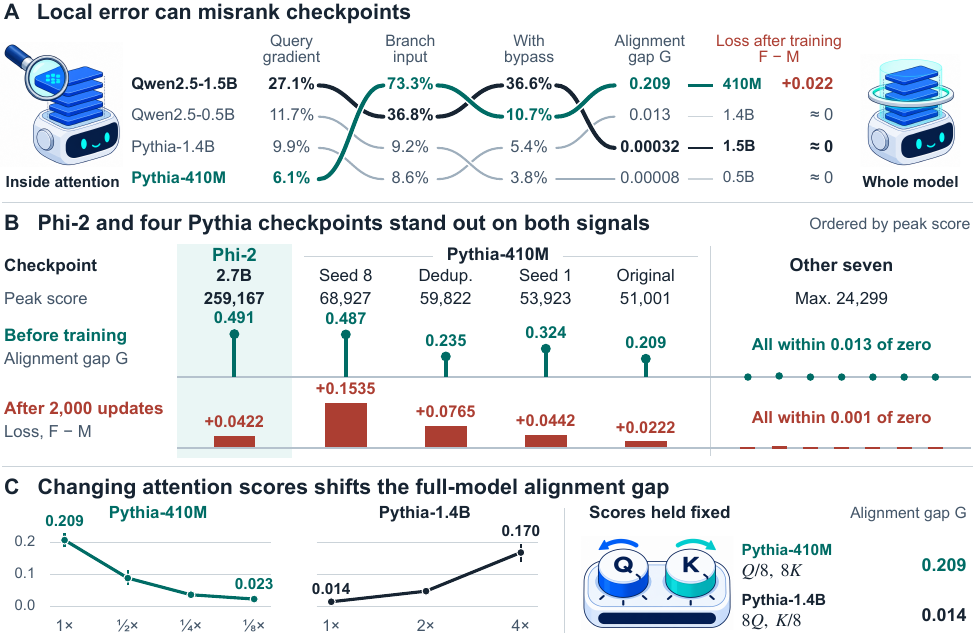}
\caption{Peak attention scores and full-model gradients identify the same five checkpoints.
(A) The first three columns rank local errors at the query gradient,
after projection and normalization, and after adding the residual
gradient. The last two rank the full-model alignment gap $G$ and loss increase.
(B) Across twelve checkpoints, the five with the highest absolute scores before
softmax had the largest $G$ and loss increases under FlashAttention.
Loss is the median paired difference ($F-M$, nats/token) after 2,000
updates at a learning rate of $10^{-5}$; $\approx 0$ denotes magnitude below 0.001.
(C) With weights fixed, rescaling queries in the final three layers shifts $G$. Scaling keys
inversely preserves the scores and keeps $G$ near baseline. Error bars give 95\% bootstrap
intervals over twelve batches (Appendix~\ref{app:signals}).}
\label{fig:signals-v3}
\end{figure*}

\section{RQ1. When do faster updates pay off?}
\label{sec:time}

\subsection{What the Extra Updates Buy}

Switching the final three layers cost nearly the same number
of updates on Pythia-410M and SmolLM2-360M, yet $D_3$ beat
$F$ on all eight orders for Pythia and lost on all eight
for SmolLM2 (Figure~\ref{fig:opening}). The last few updates on each
learning curve explain the difference (Eq.~\eqref{eq:gain}). Continuing $D_3$ from 1,952 to
2,000 updates on Pythia lowered loss on four orders and
raised it on four. Even the smallest gain from switching at
2,000 updates was more than four times the largest change in
either direction over those 48 updates (Table~\ref{tab:short}).
On SmolLM2, the smallest loss reduction over the last 45 updates
was more than 40 times the largest absolute change from switching.

When $F$ and $M$ learned nearly equally well on the same
tokens, the extra updates decided the comparison. On GPT-2,
SmolLM2-360M and Qwen2.5-0.5B, the gap after 2,000 updates
was below 0.0009 nats per token in every pair, and $F$ won
every matched-time pair at both shared and separately tuned
rates. On Pythia-410M, $M$ and $D_3$ gave similar gains over
$F$ after 2,000 updates at separately tuned rates, but $M$
gave up 685 updates and $D_3$ only 48. At matched time $F$
beat $M$ in six of eight pairs but never beat $D_3$.

Changing the GPU reversed the ranking of $F$ and $M$ on
Pythia-410M. At a shared learning rate of $10^{-5}$, Math's
median lead after 2,000 updates was 0.0212 nats per token on
the A100 and 0.0222 on the RTX~4090. The 669 extra updates
on the A100 let $F$ overtake $M$ in seven pairs; 374 on the
4090 never sufficed. At matched time $D_3$ beat both in
eight pairs on the A100 and seven on the 4090.

\subsection{Why Math Lost Ground in Longer Runs}

Extending training on Pythia-410M from 2,000 to 20,000
updates cut Math's median lead at equal updates by nearly
two thirds, while the cost of forgoing a third of the
updates barely changed (Table~\ref{tab:long}). Across five
evaluations on the same 128 blocks, the lead narrowed at
every successive point on all eight orders. Yet $D_3$
recovered a steady share of that lead, with medians ranging
from 80\% to 86\%. At matched time, FlashAttention's median
lead over Math grew from 0.0066 to 0.0199 nats per token.
Its deficit to $D_3$ fell from 0.0173 to 0.0044, narrowing
on every order.

At 20,000 updates, $D_3$ retained 80\% of all-Math's
equal-update gain while giving up only 7\% as many updates.
Switching the other 21 layers lowered loss by another 0.0014
nats per token (median), but in every pair the extra penalty
from fewer updates was more than seven times the extra gain.
All eight orders ranked $M$ first, $D_3$ second and $F$ last
after 20,000 updates each. At the calibrated time budget,
$D_3$ came first, then $F$ and $M$. At an earlier evaluation,
$D_3$ still beat $F$ on all seven orders where it used less
recorded update time (Appendix~\ref{app:timing}).

\section{RQ2. What predicts sensitivity?}
\label{sec:signals}

On four independently pretrained Pythia-410M checkpoints
from PolyPythias, FlashAttention gained the same 642 updates
over Math. It won on every data order for two checkpoints
but only once across the other two. With architecture and
speedup held fixed, the choice of backend thus depended on
the pretrained weights. To look for a signal available before
training, we followed differences between the two backends
from inside attention to the gradient reaching the optimizer.

\subsection{Why Local Errors Can Mislead}

We first compared local errors across architectures.
Of the four checkpoints in Figure~\ref{fig:signals-v3}A,
Pythia-410M had the smallest peak relative error in FlashAttention's query
gradient (6.1\%) but the largest loss increase over Math
after 2,000 updates (median 0.022 nats per token).
Qwen2.5-1.5B had the largest error (27.1\%) and almost no
change in loss.

The ranking changed twice within the attention block.
We replayed all 100 layers across the four checkpoints with
identical inputs and incoming gradients for both backends
and the FP32 reference. After backpropagation through the
input projection and normalization, Pythia-410M ranked first
in relative error at the attention-branch input. In its final
layer, the error norm rose modestly across normalization
while the reference norm fell to 29\% of its previous value.
Adding the residual gradient to both paths left the error
vector unchanged but increased the reference norm nearly
sevenfold. Relative error fell from 73.3\% to 10.7\%,
putting Qwen back on top.

\subsection{Two Signals Identify the Same Five Checkpoints}

By the time the gradient reached the optimizer, the ranking
had reversed again. Relative to Math, FlashAttention reduced
full-model gradient alignment with FP32 by 0.209
on Pythia-410M but just 0.00032 on Qwen. Their peak attention
scores followed the same order (51,001 versus 24,299).
Across the twelve checkpoints trained at a shared learning
rate, the five highest peaks coincided with the five largest
alignment gaps (Figure~\ref{fig:signals-v3}B). After 2,000
updates, the median increase in loss under FlashAttention
exceeded 0.02 nats per token on each of the five, whereas
the median difference on each of the other seven was below
0.001 in magnitude.

The separation held even on single blocks of text in the
wider survey. Of 55 checkpoints with both measurements,
ten had $G>0.20$ and 45 had $|G|<0.014$. The lowest peak
on any 1,024-token block in the first group exceeded the
highest in the second (47,757 versus 26,165;
Appendix~\ref{app:signals}). On four new checkpoints outside the
survey, we recorded the scan's choices (Section~\ref{sec:prescan})
before computing any gradients. The scan kept FlashAttention on
Granite-3.1-2B, StarCoder2-3B, Qwen2.5-3B and SmolLM3-3B.
All four had $|G|<0.006$ in every repeat
(Appendix~\ref{app:prospective}).

Checkpoints from the same family could fall on opposite sides
of this divide. Phi-1.5 peaked at 4,236 ($G<0.0001$), while
Phi-2 (2.7B) reached the survey's highest peak, 259,167
($G=0.491$), in layer 29 of 32. Among the nine PolyPythias
checkpoints, seven had large gaps. The two exceptions, both
of which had loss spikes during pretraining~\citep{wal2025poly},
were precisely the two on which the 642 extra updates let
FlashAttention win every matched-time comparison. On the two
high-gap checkpoints we continued training, Math won seven
of eight orders on one and all eight on the other.

Changing the fast backend preserved the distinction between
high- and low-gap checkpoints. On three Pythia-410M checkpoints
and Phi-2, memory-efficient
attention and cuDNN also trailed bfloat16 Math in gradient
alignment by at least 0.18. On four low-gap checkpoints,
every measured difference was below 0.0004 in magnitude.
The groups remained distinct even on individual batches
(Appendix~\ref{app:phi-probe}).

\subsection{How Attention Scores Affect Gradient Alignment}

Lowering attention scores in Pythia-410M's final three layers
nearly closed the gradient gap, while raising them in
Pythia-1.4B's final three widened a small gap
(Figure~\ref{fig:signals-v3}C). With the weights fixed,
we scaled queries identically for both bfloat16 backends
and the FP32 reference. Each halving on Pythia-410M narrowed
$G$, from 0.209 to 0.023 at one-eighth scale. Each doubling
on Pythia-1.4B widened it, from 0.014 to 0.170 at fourfold
scale. Rescaling a query changes both its magnitude and its dot
products with keys. To isolate the effect of the attention
scores, we repeated the intervention while scaling the keys
by the reciprocal factor. This preserved every score despite
the change in query magnitude. Under this control, dividing
queries by eight on Pythia-410M and multiplying them by eight
on Pythia-1.4B left both gaps near baseline.

The intervention on Pythia-1.4B also let us test whether
it mattered where we spent the time for three Math layers.
Keeping scores in the final three layers at four times
their original scale, we compared using Math there with
using it in the preceding three layers. Switching the layers
whose scores we had raised closed 66\% of the alignment gap,
compared with 22\% for their neighbors. The final three layers
restored more alignment on all twelve batches.

\begin{figure*}[t]
\centering
  \includegraphics[width=\textwidth]{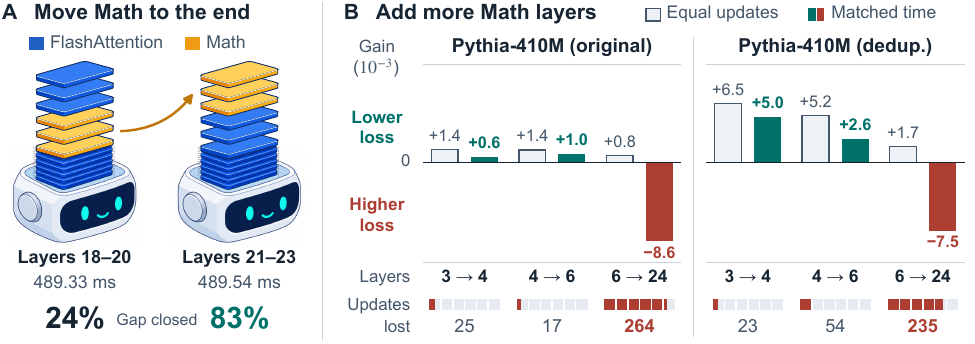}
\caption{Where to use Math and when to stop.
(A) Moving Math to the end more than tripled the share of the loss gap
closed at nearly identical speed (original Pythia-410M, zero-based layers).
(B) Going from six to 24 Math layers lowered loss at 2,000 updates but
raised it at matched time in all 16 pairs. Bars show median loss reductions
from each extension ($10^{-3}$ nats/token; eight TinyStories orders per
checkpoint at $10^{-5}$). Red strips show updates lost (50 per segment).}
\label{fig:placement}
\end{figure*}

\section{RQ3. Which layers should use Math?}
\label{sec:choice}

On Pythia-410M, moving Math from layers 18--20 to the final
three layers barely changed the cost per update but raised
the share of Math's equal-update advantage we recovered
from 24\% to 83\% (Figure~\ref{fig:placement}A). The scan
uses the peak score to decide whether to reuse this placement
on a new checkpoint. To decide how far to extend it, we
compare each additional layer with the updates it would
displace, using Eq.~\eqref{eq:gain}.

\subsection{When to Keep FlashAttention}

In the replay, the scan kept $F$ on three of seven checkpoints,
cutting mean excess loss by 80\% relative to always
switching, before scan costs
(Table~\ref{tab:policy}). Switching would have raised loss
on every order for GPT-2 and SmolLM2-360M and on six of
eight for Qwen2.5-0.5B. Appendix~\ref{app:scan-cost} charges
for the scan on two Pythia checkpoints.

\begin{table}[!b]
\newcommand{\policyrows}{%
All FlashAttention ($F$) & 22/56 & 41.28\\
All Math ($M$) & 6/56 & 11.77\\
Always switch ($D_3$) & 28/56 & 2.00\\
\midrule
$D_3$ on Pythia only & 40/56 & 8.52\\
Midpoint scan ($\mathrm{peak}\geq\sqrt{ab}$) & 30/56 & 33.15\\
Forward scan ($\mathrm{peak}>a$) & 48/56 & 0.39\\
Gradient check ($G\geq 0.10$) & 48/56 & 0.39\\
\midrule
\multicolumn{3}{@{}l}{\emph{In hindsight}}\\
Better of $F$ and $M$ per order & 28/56 & 2.97\\
Best of three per checkpoint & 48/56 & 0.37\\
}

\centering\small
\renewcommand{\arraystretch}{1.09}
\setlength{\tabcolsep}{1pt}
\begin{tabular*}{\linewidth}{@{\extracolsep{\fill}}lrr@{}}
\toprule
Choice & Wins $\uparrow$ & Excess $\downarrow$\\
\midrule
\policyrows
\bottomrule
\end{tabular*}
\caption{The forward scan and the gradient check
agreed on all seven checkpoints. We replay each rule on
eight data orders per checkpoint before charging for checks.
A win means the lowest matched-time loss among $F$, $M$
and $D_3$. Excess is the mean loss above that minimum
($10^{-3}$ nats per token).}
\label{tab:policy}
\end{table}

Two different cutoffs separated the calibration groups equally
well but led to different choices on Pythia. Holding out each
of eleven families in turn, we set $a$ to the highest peak
among the other families' checkpoints with $G<0.10$ and $b$
to the lowest with $G\geq0.10$. Any threshold from 0.02 to
0.20 gave the same bounds on the original 55 checkpoints
(Appendix~\ref{app:cutoffs}). With Pythia held out, all nine
high-gap Pythia peaks fell above $a$ (26,165) but below the
geometric midpoint $\sqrt{ab}$ (82,347).

In the replay, the two rules differed only on three Pythia-410M
checkpoints: the original, the deduplicated version and
PolyPythias seed 8. The midpoint kept $F$, while the lower
cutoff chose $D_3$, which beat $F$ in all 24 pairs at matched
time. On this evidence we fixed the lower cutoff for the
subsequent gradient test (Section~\ref{sec:signals}). With
Phi held out, the scan kept $F$ on Phi-1.5 but chose $D_3$
on Phi-2, capturing eight wins that switching only on
Pythia would have missed.

\filbreak
Across the four checkpoints where the scan recommended
switching, $D_3$ beat $F$ in all 32 pairs. Overall, the
scan chose the better of $F$ and $D_3$ in 54 of 56 pairs.
Among $F$, $M$ and $D_3$, it picked the winner 48 times,
as often as any rule choosing once per checkpoint could
have done even in hindsight. Six pairs accounted for 98\% of the
remaining excess loss: in each, $D_3$ beat $F$ but $M$ did
better still.

\subsection{Where to Switch and When to Stop}

In all six pairs where $M$ beat $D_3$, extending the switch
to a fourth layer put the mixture ahead of $M$. It also
lowered loss in 15 of the 18 comparisons where $D_3$ already
beat both uniform backends. Across the three Pythia-410M
checkpoints, $D_4$ beat the best of $F$, $M$ and $D_3$ in
21~of~24 pairs at the calibrated budget
(Appendix~\ref{app:fourth}).

At fixed weights, we compared three ways to extend $D_3$
by adding layer 18, 19 or 20. Layer 20, adjacent to the
block, improved alignment most on six of seven high-gap
PolyPythias checkpoints. Median additional recovery of
the gradient gap was 12.2 percentage points for layer 20
and under four for either alternative (Appendix~\ref{app:choice}).

After 2,000 updates, $D_3$ recovered 83\% of Math's lead
on the original and deduplicated Pythia-410M checkpoints.
That left a gap of 0.0035 nats per token on the original and 0.0130 on the deduplicated
checkpoint. A fourth layer cost 25 and 23 updates,
respectively, but lowered matched-time loss on five of
eight orders for the original and all eight for the
deduplicated checkpoint. On the latter, extending Math
to six layers lowered loss again on every order; switching
the remaining 18 raised it on all eight (Figure~\ref{fig:placement}B).

Phi-2~\citep{phi2023} started with twice the gradient gap
of deduplicated Pythia-410M, yet the final three layers
closed 99.8\% of its equal-update loss gap without a new
search. Switching the other 29 gained just 0.00015 nats
per token (median) and cost 615 updates. At matched time
even the worst $D_3$ run beat the best with either uniform
backend (Table~\ref{tab:transfer}).

\begin{table}[!b]
\centering\small
\begin{tabular*}{\linewidth}{@{\extracolsep{\fill}}lrrr@{}}
\toprule
Phi-2 & Worst $D_3$ & Best $M$ & Best $F$\\
\midrule
Full model & 1.09618 & 1.09885 & 1.12462\\
LoRA & 1.15377 & 1.16016 & 1.22494\\
\bottomrule
\end{tabular*}
\caption{Even the worst $D_3$ run beat the best
with either backend alone. Each row compares eight data
orders at matched time on TinyStories. Lower loss is better
(nats/token; Appendices~\ref{app:phi-ranges} and~\ref{app:adapter-confirm}).}
\label{tab:transfer}
\end{table}

\subsection{The Cost of a Gradient Check}

All three disagreements between the scan and gradient check
among 55 checkpoints involved Qwen2.5-1.5B variants. With
Qwen held out, the base model's peak (24,299) fell between
$a$ (20,969) and $b$ (51,001). The scan chose $D_3$.
Checking twelve batches favored $F$, saving 58--60 updates
per run at a one-time cost of 104 updates beyond the scan.
Charged to one run, the check left $F$ 44--46 updates behind
$D_3$, with lower loss on four of eight orders. Split across
two runs, it would put $F$ 6--8 updates ahead per run
(Appendix~\ref{app:choice}).

\subsection{Reusing the Same Three Layers}
\label{sec:transfer}

The placement we found using full-model gradients on
Pythia-410M carried over to Phi-2 even when we froze the
base model and trained only 2.6 million parameters in query
and value
LoRA adapters~\citep{hu2021lora}.
Tuning each configuration separately at 352 updates selected
the same rate for $D_3$ and $M$. At that point their losses
differed by less than 0.001 nats per token on every order.
At matched time, even the worst $M$ run beat the best $F$
run despite completing just 190 updates to $F$'s 352.
Restricting Math to the final three layers gave the adapters
135 more updates than $M$. Total time spent on updates differed
by at most 0.33 seconds in each pair, and even the worst
$D_3$ run beat the best $M$ run (Table~\ref{tab:transfer}).

The same placement also improved over $F$ when we changed
the training text to WikiText-103. On the original and deduplicated
Pythia-410M, $D_3$ recovered 85\% and 92\% of Math's
equal-update lead, respectively, and beat $F$ at matched
time on every order.
For the full-model runs on TinyStories, the gain in
next-token prediction extended to the final word of a
passage. On LAMBADA~\citep{paperno2016}, $D_3$ improved
last-word accuracy over $F$ by 3.18 percentage points on deduplicated
Pythia-410M and 5.12 on Phi-2 after 2,000
updates (one order per checkpoint). PIQA
and HellaSwag scores on Pythia changed little
(Appendix~\ref{app:choice}).

\section{Discussion}

On Phi-2, three layers recovered nearly all of Math's
equal-update advantage. Deduplicated Pythia-410M started
with a smaller gradient gap but still gained from extending
the switch to six layers. The alternative to spending time
on another Math layer is to update the whole model more
often. By Eq.~\eqref{eq:gain}, the extra layer pays when its
gain on the same tokens exceeds the value of those updates,
which depends on the GPU and the learning curve.

A gradient check draws on the same budget as an extra Math
layer, but its cost can be shared across runs. When the check
lets us keep FlashAttention, we pay once and save time on
every run that reuses the decision. If it simply confirms the
switch, reusing the answer saves no updates.

\section{Conclusion}

FlashAttention can win a model-wide comparison without
being the right choice for every layer. For all-Math
to win, the gains in a few sensitive layers have to
justify slowing down the entire model.
We use full-model gradients to locate those layers on
one checkpoint and calibrate a peak-score cutoff across
families. A single forward scan then tells us when to
reuse the placement. Keeping FlashAttention elsewhere
buys more updates for every layer, including the ones
that use Math.

\section*{Limitations}

Our bfloat16 continued training runs on TinyStories and
WikiText-103 cover up to 81.92 million tokens on Pythia-410M. The adapter comparison uses rank-eight query and
value adapters on Phi-2 and 352 updates on TinyStories.
The downstream
comparisons use one data order per checkpoint after 2,000
updates, so the LAMBADA intervals describe variation across
passages for those trained weights.

Some checkpoints were chosen for continued training because
their signals differed. This sampling supports comparisons
between checkpoints but does not estimate how common
sensitivity is. Two families accounted for the large gradient
gaps in the joint survey. The peak-score bounds depend on
the calibration families. The four prospective checks
test predictions of gradient gaps at fixed weights.
Our comparisons with memory-efficient and cuDNN
attention measure gradients at fixed weights; training
comparisons use FlashAttention and Math.

The time a layer costs depends on hardware, kernel versions,
sequence length and batch shape. We measured the cost of
checking gradients on Qwen2.5-1.5B and charged for the
forward scan on two Pythia checkpoints
(Appendix~\ref{app:scan-cost}).

\section*{Acknowledgments}
We used AI tools to refine the figures, critically review the
manuscript, and analyze the code.

\clearpage
\appendix
\section{Evaluation and Timing}
\label{app:timing}

\subsection{What the loss measures}

We average next-token negative log likelihood over 1,023 targets
per block. For full-model A100 and RTX~4090 comparisons we score all arms
with FP32 Math on the same 1,024 held-out blocks (1,047,552
targets). We pair losses within a data order and tokenizer.
Development uses separate data.

\noindent\emph{A800 panels.} For the A800 equal-update
comparisons we use 16 blocks. On the original Pythia-410M, the
ten-order cohort used bfloat16 Math for common scoring. The
five-order replication, Pythia-1.4B and Qwen2.5-1.5B used FP32 Math
with five orders per learning rate. We use the latter two cohorts
at $10^{-5}$ for the comparison of 12 checkpoints in RQ2.

\subsection{Calibrating the update budget}

We time training updates with GPU synchronization. On the A100,
we benchmark the configurations in forward and reverse order.
We take the median time for updates 5--12 in each pass, then the
median of those two values. On the RTX~4090, the original four-way
placement study reversed the order in the second round and timed
100 updates per round after 32 warmup updates.

\noindent\emph{Tuned comparison.}
On Pythia-410M in Table~\ref{tab:short}, each configuration starts
with learning rates $\{1,3,10,30,50\}\times 10^{-6}$. We refine
around the best rate on 128 development blocks and compare
finalists on new data orders before scoring the test panel.
The calibrated counts for $F$, $D_3$ and $M$ are 2,000, 1,952 and
1,315. Median recorded update times were 585.61, 584.99 and
578.58 seconds, respectively. Across the eight orders, the worst
matched-time loss with $D_3$ was 1.47571, below the best with
$F$ (1.48729) or $M$ (1.49869).

\begin{table}[!ht]
\centering\footnotesize
\setlength{\tabcolsep}{2pt}
\begin{tabular*}{\linewidth}{@{\extracolsep{\fill}}llrrrr@{}}
\toprule
GPU & $b$ & $n_b$ & Gain & Cost & Net \\
\midrule
A100 & $D_3$ & 1,950--1,952 & 0.01826 & 0.00066 & $+$0.01735 \\
     & $M$   & 1,331 & 0.02120 & 0.02890 & $-$0.00655 \\
\addlinespace[2pt]
4090 & $D_3$ & 1,932 & 0.01830 & 0.00179 & $+$0.01586 \\
     & $M$   & 1,626 & 0.02220 & 0.01289 & $+$0.00918 \\
\bottomrule
\end{tabular*}
\caption{$F$ overtook $M$ on the A100 but not on the
RTX 4090. Original Pythia-410M on TinyStories, $N=2{,}000$,
shared $10^{-5}$. The last three columns give medians over
eight pairs (Eq.~\eqref{eq:gain}, nats/token). Positive net
favors $b$ over $F$. The A100 rows use Table~\ref{tab:long}'s
short budget, not Table~\ref{tab:short}'s tuned runs.}
\label{tab:gpu-budget}
\end{table}

\noindent\emph{Shared rate.}
Table~\ref{tab:gpu-budget} compares two cohorts with their own
orders, panels and calibrations. On the 4090, $M$ used
0.98--1.52\% more update time than $F$ across both learning rates
($10^{-5}$ and $5\times10^{-5}$). At the last scheduled evaluation within
the time taken by $F$ (update 1,600 in every pair), $M$ used 0.30--0.63\%
less time and still beat $F$ in all eight pairs at each rate.
This check uses the common 16-block FP32 Math tracking panel.

\begin{table*}[t]
\centering\small
\setlength{\tabcolsep}{4pt}
\begin{tabular*}{\textwidth}{@{\extracolsep{\fill}}lrrrrrrrr@{}}
\toprule
& \multicolumn{3}{c}{Recorded update time (seconds)} &
\multicolumn{3}{c}{Calibrated budget} &
\multicolumn{1}{c}{Early} & Extra penalty \\
\cmidrule(lr){2-4}\cmidrule(lr){5-7}\cmidrule(lr){8-8}
Order & $F$ & $D_3$ & Early $D_3$ & $F-M$ & $F-D_3$ & $M-D_3$ & $F-D_3$ & / extra gain \\
\midrule
1 & 5,821.0 & 5,784.2 & 5,668.4 & $-0.02103$ & $+0.00181$ & $+0.02284$ & $+0.00039$ & 7.05 \\
2 & 5,793.7 & 5,857.2 & 5,739.5 & $-0.01913$ & $+0.00589$ & $+0.02502$ & $+0.00420$ & 27.06 \\
3 & 5,796.4 & 5,774.2 & 5,658.8 & $-0.02070$ & $+0.00482$ & $+0.02552$ & $+0.00281$ & 14.29 \\
4 & 5,788.9 & 5,827.3 & 5,710.7 & $-0.01738$ & $+0.00733$ & $+0.02471$ & $+0.00456$ & 19.48 \\
5 & 5,803.5 & 5,775.4 & 5,659.8 & $-0.01999$ & $+0.00429$ & $+0.02429$ & $+0.00273$ & 18.31 \\
6 & 5,793.5 & 5,870.9 & 5,751.0 & $-0.01896$ & $+0.00396$ & $+0.02292$ & $+0.00359$ & 16.26 \\
7 & 5,793.7 & 5,775.7 & 5,659.9 & $-0.01975$ & $+0.00454$ & $+0.02429$ & $+0.00150$ & 17.63 \\
8 & 4,724.7 & 5,849.1 & 5,732.3 & $-0.02200$ & $+0.00122$ & $+0.02323$ & $+0.00082$ & 17.29 \\
\bottomrule
\end{tabular*}
\caption{At the 20,000-update time budget, $D_3$ beat $F$ and $M$ on every order.
Orders 1--8 use seeds 975001--975008. Positive differences favor the second configuration (nats/token).
Early uses $\lfloor 0.98\,n_{D_3}\rfloor$ updates on the same trajectory and 1,024 blocks.
The last column compares the extra cost and gain of going from $D_3$ to $M$.}
\label{tab:time-orders}
\end{table*}

\subsection{Training to 20,000 updates}

We shuffle successive sets of 8,000 training blocks without cycling
through the first set again. All three configurations use the same
eight orders and $10^{-5}$ throughout. We added $D_3$ to the
completed $F$ and $M$ comparison, pairing by order. The two A100s
used for $D_3$ were calibrated separately against $F$. Odd orders
give 1,952 and 19,521 updates; even orders give 1,950 and 19,505.
We retain the original $M$ counts of 1,331 and 13,317.

\begin{table}[!ht]
\centering\small
\setlength{\tabcolsep}{3pt}
\begin{tabular*}{\linewidth}{@{\extracolsep{\fill}}rrrr@{}}
\toprule
Updates & $L_F-L_M$ & $L_F-L_{D_3}$ & $R_{D_3}$ \\
\midrule
2,000  & 0.021802 & 0.018387 & 82.6\% \\
5,000  & 0.014937 & 0.012656 & 85.8\% \\
10,000 & 0.011097 & 0.009253 & 83.0\% \\
15,000 & 0.008558 & 0.006511 & 80.0\% \\
20,000 & 0.007328 & 0.006010 & 82.0\% \\
\bottomrule
\end{tabular*}
\caption{Math's lead over $F$ narrowed at every evaluation
on every order. Medians over eight pairs on the same first 128
held-out blocks. Table~\ref{tab:long} uses all 1,024 blocks.}
\label{tab:tracking}
\end{table}

\noindent\emph{What three layers retain.}
Table~\ref{tab:tracking} follows the same 128 blocks throughout.
On the full panel the median recovery $R_{D_3}$ was 83.95\%
at 2,000 updates and 80.26\% at 20,000. The fraction of all-Math's
missed updates attributable to the last three layers is
$(N-n_{D_3})/(N-n_M)$. It was 7.17--7.47\% at the shorter
budget and 7.17--7.41\% at the longer one.

\noindent\emph{What the other 21 layers add.}
Write $P_b=L_b(n_b)-L_b(N)$ for the penalty in
Eq.~\eqref{eq:gain}. At $N=20{,}000$, extending Math from three
layers to 24 adds $P_M-P_{D_3}$ to the penalty and
$L_{D_3}(N)-L_M(N)$ to the equal-update gain. Their respective
medians were 0.02587 and 0.00144 nats per token. Dividing within
each order gives ratios from 7.05 to 27.06.

\subsection{Checks on recorded update time}

Table~\ref{tab:time-orders} compares $D_3$ with the paired $F$
run at the calibrated counts and at an earlier point (19,130
updates on odd orders and 19,114 on even orders). At the earlier
point $D_3$ used 0.73--2.62\% less update time than $F$ on orders
1--7 and still had lower loss on all seven. Its median advantage
on those orders was 0.00281, compared with 0.00454 at the
calibrated counts.

The eighth $F$ run completed on a faster replacement A100.
Even at the early evaluation, $D_3$ used 21.3\% more time on
that order. All eight enter the calibrated comparison.

\noindent\emph{Replays.}
On each of the two cards, repeating the first 200 updates of
$M$ on order 1 reproduced all 800 training block losses exactly.
A separate repeat of $F$ on order 1 gave losses higher by
0.00616 and 0.00081 at 2,000 and 20,000 updates. We kept the
original paired run in both comparisons.

\subsection{Paired inference}

Table~\ref{tab:time-inference} reports paired medians, keeping ties.
For independent continuous observations with a common median,
the sample range covers that median with probability
$1-2^{1-n}$, or 99.22\% for eight orders. These are pointwise
intervals. With five orders we report the observed range
(93.75\% coverage). Exact two-sided sign tests exclude ties.

\begin{table}[!ht]
\centering\footnotesize
\setlength{\tabcolsep}{1.5pt}
\begin{tabular*}{\linewidth}{@{\extracolsep{\fill}}llrrr@{}}
\toprule
Budget & Contrast & Median & Interval & $p$ \\
\midrule
\multicolumn{5}{@{}l}{\textit{A100, tuned, 2,000 updates}} \\
Updates & $F-M$ & $0.0189$ & $[0.0139,0.0374]$ & 0.0078 \\
Updates & $F-D_3$ & $0.0199$ & $[0.0135,0.0372]$ & 0.0078 \\
Time & $F-M$ & $-0.0084$ & $[-0.0168,0.0111]$ & 0.2891 \\
Time & $F-D_3$ & $0.0192$ & $[0.0128,0.0354]$ & 0.0078 \\
Time & $M-D_3$ & $0.0286$ & $[0.0243,0.0312]$ & 0.0078 \\
\addlinespace[2pt]
\multicolumn{5}{@{}l}{\textit{RTX 4090, shared, 2,000 updates}} \\
Updates & $F-M$ & $0.0222$ & $[0.0160,0.0295]$ & 0.0078 \\
Updates & $F-D_3$ & $0.0183$ & $[0.0002,0.0231]$ & 0.0078 \\
Time & $F-M$ & $0.0092$ & $[0.0030,0.0167]$ & 0.0078 \\
Time & $F-D_3$ & $0.0159$ & $[0.0079,0.0211]$ & 0.0078 \\
Time & $M-D_3$ & $0.0063$ & $[-0.0086,0.0112]$ & 0.0703 \\
\addlinespace[2pt]
\multicolumn{5}{@{}l}{\textit{A100, shared, 2,000 updates}} \\
Updates & $F-M$ & $0.0212$ & $[0.0151,0.0378]$ & 0.0078 \\
Updates & $F-D_3$ & $0.0183$ & $[0.0109,0.0345]$ & 0.0078 \\
Time & $F-M$ & $-0.0066$ & $[-0.0125,0.0071]$ & 0.0703 \\
Time & $F-D_3$ & $0.0173$ & $[0.0107,0.0303]$ & 0.0078 \\
Time & $M-D_3$ & $0.0238$ & $[0.0198,0.0255]$ & 0.0078 \\
\addlinespace[2pt]
\multicolumn{5}{@{}l}{\textit{A100, shared, 20,000 updates}} \\
Updates & $F-M$ & $0.0075$ & $[0.0067,0.0108]$ & 0.0078 \\
Updates & $F-D_3$ & $0.0059$ & $[0.0039,0.0095]$ & 0.0078 \\
Time & $F-M$ & $-0.0199$ & $[-0.0220,-0.0174]$ & 0.0078 \\
Time & $F-D_3$ & $0.0044$ & $[0.0012,0.0073]$ & 0.0078 \\
Time & $M-D_3$ & $0.0243$ & $[0.0228,0.0255]$ & 0.0078 \\
\bottomrule
\end{tabular*}
\caption{Pythia-410M at equal updates and matched time.
Positive differences in nats per token favor the second configuration.
All eight orders enter each row. The intervals use unrounded
paired losses; $p$ values are unadjusted. The primary long-run
comparison is $F-D_3$ at matched time.}
\label{tab:time-inference}
\end{table}

\noindent\emph{External checkpoints.}
On GPT-2, SmolLM2-360M and Qwen2.5-0.5B the planned family
comprised two contrasts (uniform backends, and depth versus
individual layer ranking), two budgets and two tuning settings
per checkpoint. We applied Holm correction across these 24 tests.
For $F$ versus $M$ at matched time, all six comparisons favored
$F$ on eight of eight orders (raw $p=0.0078125$, adjusted
$p=0.1875$ each). At equal updates all six adjusted $p$ values
were 1. The shared and tuned settings reuse the same two uniform
runs on each Qwen order, giving 40 distinct matched-time pairs
across the three checkpoints.

\section{Measurements Before Training}
\label{app:signals}
\newcommand{\screenRows}{%
PolyPythias-410M (seed 5) & 69,652 & $0.3551362$ & Cerebras-GPT-111M & 231 & $0.0000233$ \\
PolyPythias-410M (seed 6) & 67,779 & $0.4642705$ & distilgpt2 & 206 & $0.0000153$ \\
PolyPythias-410M (seed 2) & 58,266 & $0.3401904$ & OPT-350M & 198 & $-0.0004679$ \\
PolyPythias-410M (seed 9) & 53,364 & $0.4748703$ & gpt2-large & 92 & $0.0000005$ \\
PolyPythias-410M (seed 7) & 51,177 & $0.3826540$ & SmolLM2-135M-Instruct & 92 & $-0.0000076$ \\
Qwen2.5-Math-1.5B & 26,165 & $0.0002308$ & SmolLM2-1.7B & 64 & $-0.0001224$ \\
Qwen2.5-1.5B-Instruct & 24,262 & $0.0005744$ & SmolLM2-135M & 62 & $0.0000104$ \\
Polyglot-Ko-1.3B & 13,007 & $0.0007533$ & StableLM-3B-4E1T & 59 & $-0.0006921$ \\
OPT-1.3B & 10,381 & $0.0004742$ & OPT-125M & 59 & $0.0001063$ \\
Qwen2-1.5B & 8,850 & $0.0007447$ & SmolLM2-360M-Instruct & 58 & $0.0000217$ \\
RedPajama-INCITE-Base-3B-v1 & 6,549 & $0.0020403$ & OLMo-2-0425-1B & 52 & $-0.0003191$ \\
Phi-1.5 & 4,236 & $0.0000218$ & SmolLM-360M-Instruct & 52 & $0.0000045$ \\
Qwen2.5-0.5B-Instruct & 1,667 & $0.0000569$ & Qwen1.5-1.8B & 52 & $-0.0000056$ \\
Qwen1.5-0.5B & 1,552 & $0.0000942$ & SmolLM-135M-Instruct & 50 & $-0.0000019$ \\
Qwen1.5-0.5B-Chat & 1,542 & $0.0003028$ & Qwen3-0.6B-Base & 49 & $0.0000146$ \\
Qwen2.5-Coder-0.5B-Instruct & 1,462 & $0.0000439$ & Qwen3-0.6B & 48 & $-0.0000190$ \\
stablelm-2-zephyr-1\_6b & 1,184 & $-0.0000887$ & SmolLM-360M & 47 & $0.0000061$ \\
Qwen2-0.5B-Instruct & 1,046 & $0.0000541$ & SmolLM-135M & 46 & $-0.0000027$ \\
Qwen2-0.5B & 1,046 & $0.0002108$ & OLMo-1B-0724 & 28 & $-0.0000121$ \\
Qwen2.5-Coder-0.5B & 1,030 & $0.0001252$ & Pythia-70M & n/a & $0.62652$ \\
Cerebras-GPT-1.3B & 322 & $0.0000022$ & Pythia-160M & n/a & $0.40073$ \\
GPT-2 Medium & 310 & $-0.0000003$ & Pythia-2.8B & n/a & $0.00947$ \\
Cerebras-GPT-590M & 307 & $0.0000048$ & Pythia-1B & n/a & $\approx 0$ \\
Cerebras-GPT-256M & 254 & $0.0000035$ & TinyLlama-1.1B & n/a & $-0.00001$ \\
}
\newcommand{\siteRows}{%
Pythia-410M & 6.08 (23) & 0.65 (23) & 0.22 (1) & 0.67 (23) & 15.48 (23) & 73.28 (23) & 10.70 (23) \\
Pythia-1.4B & 9.93 (22) & 0.63 (23) & 0.22 (0) & 0.98 (22) & 4.93 (23) & 8.58 (23) & 5.38 (22) \\
Qwen2.5-0.5B & 11.70 (1) & 0.75 (23) & 0.40 (22) & 1.95 (1) & 5.77 (1) & 9.20 (1) & 3.78 (1) \\
Qwen2.5-1.5B & 27.08 (0) & 0.65 (0) & 0.38 (16) & 3.09 (0) & 16.34 (0) & 36.79 (0) & 36.56 (0) \\
}
\newcommand{\scoreRows}{%
Pythia-410M & 1 & 1 & 0.2089 & 0.1862 & 0.2306 \\
Pythia-410M & 1/2 & 1 & 0.0889 & 0.0667 & 0.1132 \\
Pythia-410M & 1/4 & 1 & 0.0363 & 0.0277 & 0.0456 \\
Pythia-410M & 1/8 & 1 & 0.0226 & 0.0141 & 0.0316 \\
Pythia-410M & 1/8 & 8 & 0.2093 & 0.1868 & 0.2315 \\
Pythia-410M & 2 & 1 & 0.3511 & 0.3309 & 0.3720 \\
Pythia-410M & 4 & 1 & 0.3090 & 0.2724 & 0.3428 \\
Pythia-1.4B & 1 & 1 & 0.0142 & 0.0124 & 0.0159 \\
Pythia-1.4B & 2 & 1 & 0.0476 & 0.0379 & 0.0582 \\
Pythia-1.4B & 4 & 1 & 0.1696 & 0.1382 & 0.1981 \\
Pythia-1.4B & 8 & 1 & 0.1779 & 0.0208 & 0.2970 \\
Pythia-1.4B & 8 & 1/8 & 0.0143 & 0.0125 & 0.0160 \\
}

\begin{table*}[t]
\newcommand{\abcCheckpointRows}{%
Phi-2 & 259,167 & $ 0.49109232$ & $ +0.04220640$ \\
PolyPythias-410M (seed 8) & 68,927 & $ 0.48693927$ & $ +0.15347766$ \\
Pythia-410M (deduplicated) & 59,822 & $ 0.23543113$ & $ +0.07648163$ \\
PolyPythias-410M (seed 1) & 53,923 & $ 0.32426318$ & $ +0.04418825$ \\
Pythia-410M (original) & 51,001 & $ 0.20924807$ & $ +0.02220480$ \\
\midrule
Qwen2.5-1.5B$^{\ddagger}$ & 24,299 & $ 0.00031919$ & $ -0.00000072$ \\
Pythia-1.4B$^{\ddagger}$ & 20,969 & $ 0.01296578$ & $ +0.00068000$ \\
Qwen2.5-0.5B & 2,249 & $ 0.00007536$ & $ -0.00000400$ \\
GPT-2 & 362 & $ 0.00015929$ & $ -0.00001654$ \\
PolyPythias-410M (seed 3)$^{\dagger}$ & 75 & $ 0.00000123$ & $ -0.00006080$ \\
PolyPythias-410M (seed 4)$^{\dagger}$ & 64 & $ 0.00000219$ & $ +0.00003489$ \\
SmolLM2-360M & 52 & $ -0.00000355$ & $ -0.00000402$ \\
}

\centering
\small
\renewcommand{\arraystretch}{1.13}
\begin{tabular*}{.94\textwidth}{@{\extracolsep{\fill}}lrrr@{}}
\toprule
Checkpoint & Peak score & Alignment gap $G$ & Median loss difference $F-M$\\
\midrule
\abcCheckpointRows
\bottomrule
\end{tabular*}
\caption{The five highest peaks before continued training identify the five largest loss increases under FlashAttention.
These are the twelve checkpoints in Figure~\ref{fig:signals-v3}.
We sort by peak absolute attention score before the first update (rounded to the nearest integer).
$G$ is the difference in gradient alignment with FP32 Math, $C_M-C_F$.
The last column reports the median paired difference in nats per token at 2,000 updates on TinyStories with learning rate $10^{-5}$.
Positive values favor Math.
$\dagger$ Pretraining loss spikes. $\ddagger$ Evaluated on 16 held-out blocks.}
\label{tab:abc-checkpoints}
\end{table*}

\begin{table*}[t]
\centering
\footnotesize
\setlength{\tabcolsep}{2pt}
\begin{tabular*}{\textwidth}{@{\extracolsep{\fill}}lrr@{\hspace{12pt}}lrr@{}}
\toprule
Checkpoint & Peak & $G$ & Checkpoint & Peak & $G$\\
\midrule
\screenRows
\bottomrule
\end{tabular*}
\caption{Gradient measurements for the 48 survey checkpoints without paired continuation runs.
Read down the left half, then the right. Peak denotes the largest absolute score before softmax, rounded to the nearest integer.
The last five have no peak measurement (n/a); $\approx 0$ here means $|G|<10^{-5}$.}
\label{tab:screen-extra}
\end{table*}

\noindent\emph{Which checkpoints enter each comparison.}
Tables~\ref{tab:abc-checkpoints} and~\ref{tab:screen-extra}
list the 60 checkpoints in the gradient survey. Of the 55 with
peak scores, ten had $G>0.20$: the original and deduplicated
Pythia-410M, seven PolyPythias-410M seeds and Phi-2.
Pythia-70M and Pythia-160M also had large gaps. On these two
checkpoints both bfloat16 backends raised forward loss relative to
FP32 Math by roughly 1.70 and 0.50 nats per token, respectively.

The 12 continuations include seven initial checkpoints, four
PolyPythias checkpoints selected to contrast high and low $G$, and
Phi-2, selected after screening. PolyPythias seeds 1 and 8 had high
peaks in different layers (23 and 20); seeds 3 and 4 were the two
low-gap runs with pretraining loss spikes~\citep{wal2025poly}.
We calibrated the same 2,000 updates of $F$ and 1,358 of $M$ for
all four checkpoints. Their median paired differences $F-M$ at
matched time were $+0.0184$, $+0.1286$, $-0.0289$ and $-0.0406$
nats per token, respectively.

\noindent\emph{Individual input blocks.}
For each 1,024-token block, we reconstructed scores from query
and key tensors and took the maximum absolute value over heads,
layers and visible positions. We recorded 48 blocks each on
33 checkpoints and eight each on 22. Across the 1,760 block
measurements the lowest peak for the ten high-$G$ checkpoints
was 47,757.2 (original Pythia-410M); the highest for the other
45 was 26,164.6 (Qwen2.5-Math-1.5B). Blocks are repeated
measurements within checkpoints. Figure~\ref{fig:signals-v3}B
uses the maximum across blocks for each of the 12 continuations.

\begin{table*}[t]
\centering
\footnotesize
\setlength{\tabcolsep}{2.5pt}
\begin{tabular*}{\textwidth}{@{\extracolsep{\fill}}lrrrrrrr@{}}
\toprule
Checkpoint & $dQ$ & $dK$ & $dV$ & Joint & Projection & Branch input & With bypass\\
\midrule
\siteRows
\bottomrule
\end{tabular*}
\caption{The error ranking changes as gradients propagate through the attention block.
Each column gives the peak relative gradient error of FlashAttention in percent and the corresponding layer (zero-based).
Joint combines query, key and value gradients. Projection and branch input follow the gradient back through the input projection and normalization. The last column adds the same bypass gradient to both paths.}
\label{tab:local-sites}
\end{table*}

\noindent\emph{A follow-up screen at 6--7B parameters.}
We measured the same peak statistic on 48 blocks each for
GPT-J-6B, Falcon-7B and Pythia-6.9B. Before screening, we limited
gradient checks to peaks above 10,000. The first two peaks were 38 and 51;
neither checkpoint received a gradient check. Pythia-6.9B
peaked at 23,569 in layer 30. Its gradient cosines were
0.9572 for Math and 0.9180 for FlashAttention
($G=0.0392$). We pooled inner products across twelve batches
of four blocks and took the median of three FlashAttention
repeats. This follow-up is separate from the original survey.

\noindent\emph{Local backward replay.}
We supplied identical bfloat16 queries, keys, values and incoming
gradients to both backends. For the local reference we promoted
those tensors to FP32 and used Math. The full-model reference in
Eq.~\eqref{eq:alignment} recomputes the entire forward pass in FP32.
For each site in each layer we divided the sum of squared error
norms across 12 batches by the sum of squared reference norms and
took the square root. We averaged over three FlashAttention repeats
before taking the maximum over layers at each site
(Table~\ref{tab:local-sites}). Omitting any single batch preserved
the ordering at each of the three sites in Figure~\ref{fig:signals-v3}A.

In layer 23 of Pythia-410M the gradient error norm grew from
0.00384 to 0.00521 across layer normalization in the backward
pass, while the reference norm fell from 0.02480 to 0.00712.
Adding the common bypass gradient raised the reference norm to
0.04876 and left the error norm at 0.00521.

\begin{table}[t]
\centering
\footnotesize
\setlength{\tabcolsep}{1.6pt}
\begin{tabular*}{\columnwidth}{@{\extracolsep{\fill}}lrrrrr@{}}
\toprule
Checkpoint & $Q$ & $K$ & $G$ & Low & High \\
\midrule
\scoreRows
\bottomrule
\end{tabular*}
\caption{Changing query magnitude while preserving attention scores leaves $G$ near baseline.
$Q$ and $K$ give multipliers. Low and High are the bounds of
paired 95\% bootstrap intervals for $G$. The two rows with
$K\ne1$ preserve the dot products.}
\label{tab:score-scales}
\end{table}

\noindent\emph{Changing scores and restoring Math.}
Table~\ref{tab:score-scales} uses a separate replay from the
survey, with its own unscaled baselines. We pooled dot products
and squared norms over twelve batches for each cosine and
averaged the three FlashAttention repeats. For each of 10,000
paired bootstrap resamples we recomputed these pooled cosines.
Intervals use the 2.5th and 97.5th percentiles.

In the separate placement comparison on Pythia-1.4B, quadrupling
queries in layers 21--23 gave $G=0.1672$. Restoring Math there
improved alignment by 0.1109 versus 0.0370 for layers 18--20.
The difference was 0.0739 (paired 95\% bootstrap interval
$[0.0460,0.1001]$, 4,096 resamples). We observed 66.4\% and 22.1\%
recovery, respectively (prior predictions: $\geq 70\%$ and
$\leq 20\%$). When we instead scaled layers
13--15 by the development-selected factor of eight, restoring
those layers outperformed restoring the final three on six of
twelve batches (difference $-0.0530$, interval
$[-0.1402,0.0316]$).

\subsection{Prospective predictions on four checkpoints}
\label{app:prospective}

We chose four checkpoints before screening: two from families
outside the original survey and two new members of families
already represented. We kept the original 55 calibration
records fixed, excluding the target family when present.
For each checkpoint we saved the predictions before the
first backward pass. We measured the full gradient on all
four, regardless of the prediction.

\begin{table}[!ht]
\centering\footnotesize
\setlength{\tabcolsep}{1.5pt}
\begin{tabular*}{\linewidth}{@{\extracolsep{\fill}}lrrrr@{}}
\toprule
Checkpoint & Peak & Last & Pick & $G$ \\
\midrule
Granite-3.1-2B-Base & 103.9 & 97.5 & $F$ & $-0.000106$ \\
StarCoder2-3B & 80.4 & 22.8 & $F$ & $0.000015$ \\
Qwen2.5-3B & 1240.1 & 32.6 & $F$ & $0.005038$ \\
SmolLM3-3B & 110.4 & 11.6 & $F$ & $-0.000031$ \\
\midrule
Pythia-410M & 49382.9 & 40453.1 & $D_3$ & $0.202425$ \\
Qwen2.5-1.5B & 24269.9 & 18.7 & $D_3$ & $0.000313$ \\
\bottomrule
\end{tabular*}
\caption{The scan kept $F$ on all four new checkpoints.
Each had $|G|<0.006$. We recorded the choices before backpropagation.
Peak covers all layers; Last covers the final layer alone.
Pick uses the primary cutoff $a$. The last two rows are
repeat controls only.
$G$ is the median across three FlashAttention repeats.}
\label{tab:prospective}
\end{table}

We tokenized the same TinyStories prefix for each model and
used twelve batches of four 1,024-token blocks. For each
repeat we pooled inner products and squared norms across
all batches as in Eq.~\eqref{eq:alignment}. We classified the
gap as large if all three values reached 0.10 and small if
all three fell below it, leaving mixed results undecided.

The primary cutoff was 20,969 for Qwen and 26,165 otherwise.
We also recorded two midpoint predictions: one using the
global peak and one using only the last layer, recalibrating
both bounds on that layer. The latter cutoff was 28,114
except for Pythia (31,545). All three rules chose $F$ on
all four new checkpoints. All four gaps were small, with
no false positives or undecided cases. The two repeat
controls reproduced their earlier gradient gaps
(Table~\ref{tab:prospective}).

\section{Layer Choices and Their Cost}
\label{app:choice}

\subsection{Placement and depth}

On the original Pythia-410M checkpoint, scoring layers
individually gave a prefix of three with $C_{D_3}=0.71292$,
above $C_M-0.02=0.71239$. For the placement comparison the
original reporting rule required $L_F-L_M>0.0125$ on each
paired order before summarizing recovery. This held on all
eight orders at each of the two learning rates.

\begin{table}[!ht]
\centering\footnotesize
\setlength{\tabcolsep}{1.5pt}
\begin{tabular*}{\linewidth}{@{\extracolsep{\fill}}lrrrr@{}}
\toprule
$k$ & $R_b$ & $n_b$ & Equal updates & Matched time\\
\midrule
\multicolumn{5}{@{}l}{Original Pythia-410M}\\
0 & 0\% & 2,000 & $+0.02220$ & $+0.00918$ \\
3 & 82.7\% & 1,932 & $+0.00352$ & $-0.00625$ \\
4 & 89.6\% & 1,907 & $+0.00230$ & $-0.00701$ \\
6 & 96.1\% & 1,890 & $+0.00078$ & $-0.00864$ \\
24 & 100\% & 1,626 & 0 & 0 \\
\midrule
\multicolumn{5}{@{}l}{Deduplicated Pythia-410M}\\
0 & 0\% & 2,000 & $+0.07648$ & $+0.06375$ \\
1 & 56.4\% & 1,971 & $+0.03602$ & $+0.02237$ \\
2 & 78.8\% & 1,953 & $+0.01820$ & $+0.00610$ \\
3 & 83.0\% & 1,939 & $+0.01297$ & $-0.00067$ \\
4 & 90.6\% & 1,916 & $+0.00688$ & $-0.00426$ \\
6 & 97.6\% & 1,862 & $+0.00173$ & $-0.00751$ \\
24 & 100\% & 1,627 & 0 & 0 \\
\bottomrule
\end{tabular*}
\caption{Of the depths tested, six layers gave the
largest median gain over $M$ at matched time.
The last two columns give median paired differences $L_b-L_M$
in nats per token, so negative favors $b$. Recovery is the median
of the paired fractions at 2,000 updates. All runs use
TinyStories at $10^{-5}$.}
\label{tab:depthdetail}
\end{table}

At equal updates, the median loss difference between $D_3$
and the earlier block was $-0.01381$ (pointwise interval
$[-0.04106,-0.00732]$) at $10^{-5}$ and $-0.16470$
($[-0.32946,-0.01189]$) at $5\times10^{-5}$. At the latter
rate the two blocks closed 98\% and 22\% of the gap,
respectively. Both contrasts favored $D_3$ on every order
(raw two-sided sign $p=0.00781$ each).

\noindent\emph{Deduplicated checkpoint.}
We specified depths 1, 2, 4 and 6 before running them. The
primary comparison, $D_4-D_3$, gave $-0.00646$
($[-0.00885,-0.00275]$) at 2,000 updates and $-0.00498$
($[-0.00641,-0.00331]$) at matched time. Each had eight
negative differences ($p=0.00781$). The minima across all
tested depths are exploratory.

We paired the added depths with earlier runs on different
RTX~4090 cards, retaining the original time budget. For the
deduplicated checkpoint, $D_6$ used an estimated 0.25--1.22\%
less update time than $D_4$, $F$ and $M$ across orders.
On the original checkpoint, $D_6$ ran 0.94--2.04\% over the
target. On a separate 16-block tracking panel, $D_6$ at
1,850 updates still beat both $M$ at 1,650 and $F$ at
2,000 on all eight orders.

\noindent\emph{WikiText-103.}
On the original checkpoint, only three of eight paired
$F-M$ differences exceeded 0.0125. Here the recovery fractions
are descriptive. The median of the paired fractions was
84.82\%; dividing the sums of the two differences gave 93.25\%,
and dividing their medians gave 96.85\%.

On the deduplicated checkpoint, the two bfloat16 forward
losses differed by only 0.00094 nats per token, yet the larger
deviation from FP32 Math was 0.06058. We retained the initial
screening limit of 0.05 and tested this pairing separately.
At 2,000 updates the median $F-M$ difference was 0.05697
($[0.03367,0.10705]$, $p=0.00781$) and $D_3$ closed 92.48\%
of the gap. With time matched, $D_3$ beat $F$ on all eight
orders but beat $M$ on only two.

\begin{table}[!ht]
\centering\footnotesize
\setlength{\tabcolsep}{2pt}
\begin{tabular*}{\linewidth}{@{\extracolsep{\fill}}lrrr@{}}
\toprule
Seed & Layer 18 & Layer 19 & Layer 20\\
\midrule
1 & 0.83 & 3.45 & \emph{7.17}\\
2 & \emph{15.00} & $-3.78$ & 11.09\\
5 & 7.75 & 12.59 & \emph{15.46}\\
6 & 3.67 & 2.82 & \emph{5.77}\\
7 & $-2.87$ & 4.23 & \emph{12.20}\\
8 & 0.18 & 2.58 & \emph{23.19}\\
9 & 6.17 & 9.54 & \emph{16.75}\\
\midrule
Median & 3.67 & 3.45 & \emph{12.20}\\
\bottomrule
\end{tabular*}
\caption{Layer 20 added the most gradient recovery
on six of seven checkpoints. Each entry is the
additional share of the gradient gap recovered by switching
one layer to Math on top of $D_3$, in percentage points:
$100(C_{D_3+i}-C_{D_3})/G$ for layer $i$.
Italics mark the largest gain per row.}
\label{tab:fourth}
\end{table}

\noindent\emph{Extending the block.}
Table~\ref{tab:fourth} compares three placements at fixed
weights on the seven PolyPythias checkpoints with large
gradient gaps. Leaving out any one of the twelve batches
preserved the best placement on every checkpoint: layer 18
on seed 2 and layer 20 on the other six.

\noindent\emph{PolyPythias seed 8.}
At fixed weights, $D_3$ recovered 70.58\% of the
gradient gap. Adding layer 18, 19 or 20 raised recovery to
70.76\%, 73.16\% or 93.77\%. Layer 20 gave the largest
increase on all twelve batches. By itself it recovered
4.21\%. We compared $D_3$ and $D_4$ in training and also
tested layer 20 in isolation.

Let $L_{20}$ denote the loss when only layer 20 uses Math.
The prespecified interaction at 2,000 updates was
$(L_{D_3}-L_{D_4})-(L_F-L_{20})$.
Its median was $-0.02128$ ($[-0.08391,0.03524]$;
one positive difference; $p=0.0703$). In contrast, $D_4$
itself beat $D_3$ at equal updates on every order (median
difference $-0.01233$). It also won at the calibrated time
endpoints, where it used 1.44--2.49\% more recorded update time.

\subsection{Phi-2 and downstream evaluation}
\label{app:phi-ranges}

We split the model across two A100s after layer 15. Each
update accumulated gradients from four blocks. The calibrated
counts were 2,000 for $F$, 1,898 for $D_3$ and 1,283 for $M$.
At matched time the eight losses ranged from 1.09030 to
1.09618 for $D_3$, 1.09885 to 1.10002 for $M$, and 1.12462
to 1.26754 for $F$. Recorded update time ranged from 2,056.5 to 2,063.1 seconds
across runs. $D_3$ used the least time on every order.

\begin{table}[!ht]
\centering\footnotesize
\setlength{\tabcolsep}{1.5pt}
\begin{tabular*}{\linewidth}{@{\extracolsep{\fill}}lrrr@{}}
\toprule
Contrast & Median & Interval & $p$ \\
\midrule
\multicolumn{4}{@{}l}{2,000 updates}\\
$F-M$ & $0.04221$ & $[0.03245,0.17696]$ & .0078\\
$F-D_3$ & $0.04214$ & $[0.03050,0.17669]$ & .0078\\
$M-D_3$ & $-0.00015$ & $[-0.00194,0.00044]$ & .7266\\
\midrule
\multicolumn{4}{@{}l}{Matched update time}\\
$F-M$ & $0.03237$ & $[0.02519,0.16793]$ & .0078\\
$F-D_3$ & $0.03889$ & $[0.03353,0.17576]$ & .0078\\
$M-D_3$ & $0.00842$ & $[0.00366,0.00894]$ & .0078\\
\bottomrule
\end{tabular*}
\caption{Full-model training on Phi-2. Positive
differences favor the second configuration. We report paired
medians over eight orders, pointwise intervals and two-sided sign
tests (unadjusted) as in Appendix~\ref{app:timing}. $F-M$ at 2,000 updates
was the primary comparison.}
\end{table}

LAMBADA uses one data order per checkpoint: 745101 for
deduplicated Pythia-410M and 984001 for Phi-2. Greedy exact
last-word accuracy on 5,153 passages for $F$, $M$ and $D_3$
was 35.34\%, 37.96\% and 38.52\% on Pythia and 48.28\%,
53.17\% and 53.41\% on Phi-2. Comparing $D_3$ with $F$,
switching gained 345 correct answers and lost 181 on
Pythia (net 164), versus 584 and 320 on Phi-2 (net 264).

The paired 95\% bootstrap intervals for the accuracy gains
were $[2.31,4.06]$ and $[4.00,6.23]$ percentage points
(20,000 resamples of items, conditional on these trained
weights). Exact two-sided McNemar tests with Holm correction
gave $p=1.17\times10^{-11}$ and $3.75\times10^{-18}$.
We corrected across the three pairwise comparisons on Phi-2
and across 15 tests on Pythia, including raw and length-normalized
multiple-choice scores. On Pythia the raw scores for $F$, $M$
and $D_3$ were 64.20\%, 63.17\% and 63.33\% on 1,838 labeled
PIQA items~\citep{bisk2019piqa} and 32.87\%, 32.93\% and 32.93\%
on 10,042 HellaSwag validation items~\citep{zellers2019hellaswag}.

\noindent\emph{Finding a placement versus reusing it.}
On the original Pythia-410M, locating the layers took 1,492
GPU-seconds and checking the placement took another 664,
including controls, technical repeats and profiling. For
comparison, the median combined update time of two runs of
2,000 updates each, one per uniform backend at $10^{-5}$, was
2,132 seconds. Applying the peak rule with the placement fixed
required only the forward scan, about five seconds for 48 blocks
on this checkpoint.

\subsection{Checkpoint decisions}
\label{app:cutoffs}

We set aside one of the eleven families at a time. At or
below the largest low-gap peak from other families, both
peak-based rules choose $F$. At or above the smallest
high-gap peak, both choose $D_3$. Of the 55 checkpoints,
twelve fell strictly inside the interval: nine Pythia
checkpoints and three Qwen2.5-1.5B variants (base, Math
and Instruct). Only the latter three would change decisions
after measuring $G$. We compare the rule that chooses $D_3$
inside this interval with the rule that switches when
$G\geq 0.10$.

In the seven-checkpoint replay, the lower cutoff and the
gradient check both kept $F$ on GPT-2, SmolLM2-360M and
Qwen2.5-0.5B. Both chose $D_3$ on original and deduplicated
Pythia-410M, PolyPythias seed 8 and Phi-2. We used shared-rate
TinyStories runs. On Qwen2.5-0.5B the two decreases in
matched-time loss from switching were 0.000409 and 0.000002
nats per token. The six increases ranged from 0.001054
to 0.003343. The
family baseline switches on the three Pythia checkpoints.
For the peak rule we group the Pythia and PolyPythias
checkpoints together when holding out families.

With both Phi checkpoints held out, $a=26{,}165$ and
$b=51{,}001$. Both rules chose $F$ for Phi-1.5 and $D_3$
for Phi-2. Only Phi-2 enters the training replay.

\noindent\emph{Sensitivity to calibration.}
On the 55 checkpoints, the largest low-group $G$ was
0.01297 and the smallest high-group $G$ was 0.20925.
Every cutoff from 0.02 through 0.20 therefore gave the
same bounds in all eleven folds. We then added Pythia-6.9B
from the follow-up screen (Appendix~\ref{app:signals}) and
recomputed each fold. With Pythia held out, its peak of
23,569 fell below 26,165, so the peak rule chose $F$,
as did its measured $G$. With Qwen held out, the lower
bound rose from 20,969 to 23,569. Neither peak rule
changed any of its original 55 decisions. Across all 56, ten gaps exceeded 0.20 and
the other 46 were below 0.04 in magnitude. The labels
were unchanged for any cutoff from 0.04 through 0.20.

\begin{table}[!ht]
\centering\footnotesize
\setlength{\tabcolsep}{1.5pt}
\begin{tabular*}{\linewidth}{@{\extracolsep{\fill}}lrrr@{}}
\toprule
Checks charged & $n_F$ & $L_F-L_{D_3}$ & $F$ wins\\
\midrule
None & 2,000 & $-0.000987$ & 5/8\\
Once & 1,896 & $+0.000277$ & 4/8\\
Across eight runs & 1,987 & $-0.000740$ & 6/8\\
\bottomrule
\end{tabular*}
\caption{Sharing the check across runs restores
FlashAttention's update advantage on Qwen2.5-1.5B. The calibrated $D_3$ count
was 1,940--1,942 across the two cards. Negative differences
favor $F$. The third row uses a 128-block panel; the other
two use 1,024 blocks.}
\label{tab:fee}
\end{table}

\noindent\emph{Checking the ambiguous case.}
The training comparison used the original bounds of 20,969
and 51,001, fixed before the follow-up screen. The peak of Qwen2.5-1.5B was
24,299 in the survey and 24,280 on the two-arm evaluation
stack. We compared two responses to this ambiguity: switch
directly, or check $G$ first. Each data order ran both choices
on the same card.

Both choices paid for 48 blocks of forward computation
(3.26--3.29 seconds). The gradient check took an additional
61.97--62.25 seconds for twelve batches with FP32 Math,
bfloat16 Math, three bfloat16 FlashAttention passes and
gradient reductions. We excluded loading, warmup, profiling
and scoring. For two uses, Eq.~\eqref{eq:budget} gives
1,948 updates of $F$ on either card, versus 1,940 and 1,942
for $D_3$. This is a timing calculation; Table~\ref{tab:fee}
lists the evaluated endpoints. With the checks charged once,
the ratio of actual
time including checks for $F$ versus $D_3$ was 0.9901--1.0023.
The difference in Table~\ref{tab:fee} had pointwise interval
$[-0.000723,0.002139]$ ($p=1$). With eight uses the interval
was $[-0.002807,0.001102]$ ($p=0.289$). On a common 128-block
panel, $F$ won two comparisons with the full charge and six
with one eighth of the charge.

In a post hoc check, we recomputed $C_M-C_F$ separately for
each of the twelve batches and each of three FlashAttention
repeats on each card. The maxima were 0.0006754 and 0.0006030.
Both cards used the same inputs; the repeats measure numerical
variation, not independent batches.

\subsection{A fourth layer on the same data orders}
\label{app:fourth}

For each Pythia-410M checkpoint and data order, we compare
$D_4$ with the same $F$, $M$ and $D_3$ runs used in
Table~\ref{tab:policy}.

\begin{table}[!ht]
\centering\small
\setlength{\tabcolsep}{2pt}
\begin{tabular*}{\linewidth}{@{\extracolsep{\fill}}lrrrr@{}}
\toprule
& Equal & \multicolumn{3}{c}{Matched time}\\
\cmidrule(lr){2-2}\cmidrule(l){3-5}
Checkpoint & $M$ & $M$ & $F$ & $D_3$ \\
\midrule
Original & 0/8 & 8/8 & 8/8 & 5/8 \\
Deduplicated & 0/8 & 8/8 & 8/8 & 8/8 \\
PolyPythias seed 8 & 0/8 & 8/8 & 8/8 & 8/8 \\
\bottomrule
\end{tabular*}
\caption{$M$ beat $D_4$ in all 24 pairs at equal
updates. At matched time $D_4$ beat $M$ in all 24.
Cells count $D_4$ wins against the column heading after
2,000 updates or at calibrated time endpoints on TinyStories
at $10^{-5}$.}
\label{tab:fourth-replay}
\end{table}

Where $D_3$ beat both uniform backends at matched time,
$D_4$ improved on $D_3$ in 4 of 7 pairs on the original,
4 of 4 on the deduplicated checkpoint and 7 of 7 on seed 8.
Those 15 wins plus all six reversals against $M$ (one,
four and one, respectively) give $D_4$ 21 wins in 24
pairs against the best of the three. At equal updates
$M$ beat $D_4$ and $D_4$ beat $D_3$ in every pair.

The first two checkpoints used RTX~4090 calibrations
(Appendix~\ref{app:choice}). On seed 8 the A100 calibration
gave $D_3$ 1,964 updates and $D_4$ 1,983. Recorded update
time was 1.44--2.49\% longer for $D_4$.

\noindent\emph{Timing sensitivity on seed 8.}
Linear extrapolation from $D_4$ losses at 1,983 and
2,000 updates back to 1,964 still favored $D_4$ over $D_3$
and $M$ on all eight orders. At equal counts $D_4$ still
took longer than $D_3$. Within the shortest recorded time
of $F$, $M$ and $D_3$ per order, $D_4$ fit 1,929--1,943
updates. The extrapolated advantage over the best of the
three was at least 0.00329 nats per token on every order.
Table~\ref{tab:fourth-replay} uses measured losses at the
calibrated counts.

\subsection{Charging for the forward scan}
\label{app:scan-cost}

\noindent\emph{One scan for eight runs.}
At the 1,024-block endpoints in Table~\ref{tab:policy},
$D_3$ beat $F$ in all 16 pairs on the original and
deduplicated Pythia-410M. Summed over eight orders
per checkpoint, $D_3$ used 28.27 and 94.94 fewer
seconds of RTX~4090 update time, respectively. After
charging one 48-block scan timed separately on an
RTX~4090~D (5.01 and 3.59 seconds), the savings were
23.26 and 91.35 seconds.

On the deduplicated checkpoint, a fourth layer added
24.52 seconds in total and lowered loss on every order,
still saving 66.82 seconds over $F$ including the scan.
On the original, $D_4$ used a different card calibrated
against the $D_3$ update count. Recorded totals were
9,511 seconds for $D_4$ and 7,608 for $F$;
Appendix~\ref{app:fourth} compares calibrated budgets.

\noindent\emph{Separate budgets.}
The saved $D_3$ endpoint fit within the paired $F$ run's
time in 11 of 16 pairs with the full scan charge and 15
with one eighth. For all 16 pairs we also took the last
affordable evaluation per configuration on a common
16-block tracking panel, charging only $D_3$ for the
scan. With either charge, $D_3$ beat $F$ in all 16 pairs
and both uniform backends in 11.

\section{Comparing Fast Attention Backends}
\label{app:phi-probe}

We compared FlashAttention ($F$), memory-efficient attention
($E$) and cuDNN attention ($U$) against bfloat16 Math ($M$)
at fixed weights. For each backend $b$ we measured the cosine
similarity $C_b$ of its full-model gradient to the FP32 Math
gradient, as in Eq.~\eqref{eq:alignment}. We report
$G_b=C_M-C_b$. Each comparison used the same weights and tokens
across backends, with no optimizer updates.

\begin{table*}[!t]
\centering
\small
\setlength{\tabcolsep}{4pt}
\begin{tabular*}{\textwidth}{@{\extracolsep{\fill}}lrrrrrrrr@{}}
\toprule
& & \multicolumn{3}{c}{Alignment gap $G_b$}
 & \multicolumn{4}{c}{Forward and backward time (ms)}\\
\cmidrule(lr){3-5}\cmidrule(l){6-9}
Checkpoint & $C_M$ & Flash & Efficient & cuDNN
 & Math & Flash & Efficient & cuDNN\\
\midrule
Pythia-410M (original) & .6833 & .202101 & .210465 & .180792 & 413 & 244 & 240 & 248\\
Pythia-410M (dedup.) & .4504 & .230949 & .247206 & .262873 & 413 & 245 & 242 & 250\\
PolyPythias (seed 8) & .6221 & .505576 & .531024 & .506566 & 413 & 245 & 242 & 250\\
Phi-2 & .6530 & .488493 & .571268 & .535856 & 1,473 & 900 & 940 & 910\\
\midrule
GPT-2 & .9836 & .000198 & .000359 & .000282 & 163 & 104 & 108 & 106\\
Qwen2.5-1.5B & .9995 & .000329 & n/a & .000359 & 680 & 486 & n/a & 495\\
PolyPythias (seed 3) & .9999 & .000002 & .000002 & .000001 & 413 & 244 & 240 & 248\\
PolyPythias (seed 4) & .9999 & .000004 & .000005 & .000005 & 412 & 244 & 240 & 249\\
\bottomrule
\end{tabular*}
\caption{Neither memory-efficient nor cuDNN attention closed the gradient gap on the four high-gap checkpoints.
We grouped checkpoints by their earlier FlashAttention gaps. Positive $G_b$ means that bfloat16 Math aligned more closely with the FP32 gradient.
Times cover four 1,024-token blocks and exclude the optimizer. Compare times within rows.
PyTorch had no memory-efficient kernel for the Qwen input shape (n/a).}
\label{tab:all-backends}
\end{table*}

\noindent\emph{Changing the backend.}
Among the four high-gap checkpoints in
Table~\ref{tab:all-backends}, only the original Pythia-410M
had a smaller gap with another fast backend. Even there,
cuDNN retained 89.5\% of the FlashAttention gap. The three
Pythia ranges across backends did not overlap: original,
deduplicated, then seed 8 in increasing order. Omitting the
same batch from each checkpoint preserved this ordering in
all twelve cases.

\noindent\emph{Single batches.}
Across all three fast backends, the smallest batchwise gap
in the high-gap group was 0.08378 (FlashAttention, original
Pythia-410M). The largest absolute gap in the low-gap group
was 0.00177 (cuDNN, GPT-2). The 144 and 132 observations
come from twelve batches for each available combination of
checkpoint and backend. Restricting the comparison to the
two additional backends gave 0.09292 and 0.00177,
respectively.

\noindent\emph{Inputs and aggregation.}
We took the first 48 blocks from the TinyStories screening
prefix for each tokenizer. Each of twelve batches accumulated
gradients over four successive blocks, one at a time. The
three high-gap Pythia checkpoints used identical token IDs. This
follow-up uses its own paired FlashAttention and Math readings
rather than importing the gaps from Figure~\ref{fig:signals-v3}B.
We ran each fast backend three times and bfloat16 Math once.
For each repeat we pooled gradient inner products and squared
norms across the twelve batches before computing the cosine.
We report the median cosine across repeats. For the batchwise
check we recomputed the cosines within each batch.

For each backend we disabled the alternatives and verified
the forward and backward operators on the first block in every
layer. Parameters and accumulated gradients were FP32, with
bfloat16 autocast for the test backends and TF32 disabled.
We recomputed both passes in FP32 Math for the reference.

\noindent\emph{Single-GPU measurements.}
For all checkpoints except Phi-2 we used one A100 (40 GB),
with PyTorch 2.7.1, CUDA 12.8 and cuDNN 9.7.1. We measured time
separately in two sweeps with opposite backend orders. In
each sweep we discarded four warmup batches and took the
median over the remaining eight. We report the mean of
the two medians. Pythia-1.4B was unavailable
for this follow-up and is not counted as a control.

\noindent\emph{Phi-2.}
We split the 32 layers evenly across two A100s running
PyTorch 2.10.0, CUDA 12.8 and cuDNN 9.10.2. We used the same
48 blocks as in the original Phi-2 screen. The bfloat16 Math
cosine reproduced the original two-device measurement to
eight decimal places. Each fast backend came within 0.0023
nats per token of the FP32 forward loss (Table~\ref{tab:phi-backends}).

\begin{table}[!ht]
\centering\footnotesize
\setlength{\tabcolsep}{1.5pt}
\begin{tabular*}{\linewidth}{@{\extracolsep{\fill}}lrrrr@{}}
\toprule
Checkpoint & Math & Flash & Efficient & cuDNN\\
\midrule
Original & .02107 & .02029 & .01997 & .01968\\
Dedup. & .04218 & .04283 & .04480 & .04340\\
Seed 8 & .03111 & .03149 & .03129 & .03255\\
Phi-2 & $-.00058$ & $-.00167$ & $-.00140$ & $-.00225$\\
\midrule
GPT-2 & .01923 & .01959 & .02037 & .01969\\
Qwen2.5-1.5B & .00048 & .00031 & n/a & .00043\\
Seed 3 & .00052 & .00052 & .00037 & .00051\\
Seed 4 & .00039 & .00026 & .00036 & .00035\\
\bottomrule
\end{tabular*}
\caption{Forward loss relative to FP32 Math.
Entries give the mean offset in nats per token. Rows follow Table~\ref{tab:all-backends}.
We take the median offset over repeats of each fast backend.}
\label{tab:phi-backends}
\end{table}

On Phi-2, the smallest gap across the three fast backends
exceeded 0.22 on each batch. Omitting any one batch gave
gaps of 0.465--0.511 for
FlashAttention, 0.533--0.611 for memory-efficient attention
and 0.494--0.576 for cuDNN. These are sensitivity ranges.
The three repeats share the same weights and tokens.

\noindent\emph{Adapter gradients.}
We froze the model and added rank-eight LoRA adapters
\citep{hu2021lora} to the query and value projections in
all 32 layers, with scale $\alpha/r=16/8$, seed 732001
and no dropout. For the adapter contribution $2BAx$,
we used Kaiming-uniform initialization for $A$ and zeros
for $B$. Thus $\nabla_A L=0$ initially and the nonzero
gradient coordinates are in $B$. Each reference and
test gradient includes both matrices. The loss covers all
next-token targets on the same TinyStories blocks. The
cosines were 0.9854 for Math and 0.2460 for FlashAttention.
The gap was 0.7394 (0.706--0.798 when omitting one batch).
Forward losses matched those in Table~\ref{tab:phi-backends}.

\noindent\emph{Phi-2 timing.}
We rotated backend order and synchronized both devices.
Times are medians over batches 5--12 and technical repeats,
excluding loading, clearing gradients, tracing and computing
cosines. The adapter passes took 1,231 ms for Math and
663 ms for FlashAttention.

\clearpage
\section{Training Low-Rank Adapters on Phi-2}
\label{app:adapter-training}

\noindent\emph{A gradient check after initialization.}
The zero initialization of $B$ in
Appendix~\ref{app:phi-probe} makes the initial gradient of
$A$ zero. To measure the gap once both matrices receive
gradients, we updated the adapters for 20 steps with FP32
Math at $10^{-4}$, then evaluated all three configurations
at that same state on the original 48 blocks.
Both $A$ and $B$ had nonzero gradients on every batch.
The alignment gap $C_M-C_F$ was 0.7401 at initialization in
this repeat and 0.7286 after 20 updates. At the latter point,
$C_F=0.26162$, $C_M=0.99022$ and $C_{D_3}=0.98997$.
Each cosine uses the full adapter gradient. We take the
median of three repeats for $F$ and $D_3$.

\noindent\emph{Independent learning-rate selection.}
We restarted every training run from the same initial adapters,
not the state used for the 20-step check. We trained the 2,621,440
adapter parameters with AdamW ($\beta_1=0.9$, $\beta_2=0.999$,
$\epsilon=10^{-8}$, weight decay 0.01), with four 1,024-token
blocks per update. Each run used two A100 GPUs, layers 0--15
on one and 16--31 on the other. We fixed 352 updates from timing
measurements before tuning.

We tried five common rates and three further rates per
configuration on a shared development order. If the best
rate lay at the boundary we extended the range by a factor
of three, up to $3\times10^{-3}$. Otherwise we tested the
geometric midpoint of the wider adjacent log interval, breaking
ties toward the better neighbor. The lowest loss on 128
development blocks selected the rate for each configuration
(Table~\ref{tab:adapter-grid}).

\begin{table}[!ht]
\centering\small
\setlength{\tabcolsep}{2pt}
\begin{tabular*}{\linewidth}{@{\extracolsep{\fill}}rrrr@{}}
\toprule
Rate ($10^{-5}$) & $F$ & $D_3$ & $M$\\
\midrule
1 & 1.56752 & 1.46320 & 1.46285 \\
3 & 1.47516 & 1.40085 & 1.40091 \\
10 & 1.44717 & 1.37211 & 1.37203 \\
17.32 & 1.43333 & -- & -- \\
30 & \emph{1.41695} & 1.35931 & 1.35939 \\
40.54 & 1.44286 & 1.35757 & -- \\
54.77 & 1.45185 & \emph{1.35638} & \emph{1.35625} \\
74.01 & -- & 1.35639 & 1.35677 \\
100 & 2.58440 & 1.36126 & 1.35757 \\
300 & -- & -- & 1.45872 \\
\bottomrule
\end{tabular*}
\caption{Independent tuning selected the same learning rate for $D_3$ and $M$.
Development losses on Phi-2 after 352 adapter updates. Italics mark the minimum in each column. Rates are rounded for display;
$D_3$ and $M$ both selected $\sqrt{3\times10^{-7}}$. Dashes
indicate rates outside that configuration's eight trials.}
\label{tab:adapter-grid}
\end{table}

Even at the learning rate selected by $F$, $3\times10^{-4}$,
$D_3$ lowered development loss by 0.05764 nats per token
relative to $F$. All three selected rates lay inside their
search ranges. At those rates, loss on the same 16 development
blocks fell between updates 176 and 352 for each configuration.

\noindent\emph{Held-out comparison.}
After selecting rates we used one new training order shared
by all three runs. We scored 512 new TinyStories blocks with
FP32 Math. We excluded documents already seen in the prefix
and checked that no block overlapped the earlier panels.
Table~\ref{tab:adapter-test} reports loss at equal update
counts alongside the time required to complete those updates.

\begin{table}[!ht]
\centering\small
\setlength{\tabcolsep}{2pt}
\begin{tabular*}{\linewidth}{@{\extracolsep{\fill}}lrrr@{}}
\toprule
Backend & Loss & Seconds & Added vs.\ $F$ \\
\midrule
$F$ & 1.21085 & 238.77 & -- \\
$D_3$ & 1.15079 & 258.13 & 19.37 \\
$M$ & 1.15128 & 440.09 & 201.33 \\
\bottomrule
\end{tabular*}
\caption{On one held-out order, $D_3$ nearly matched
all-Math's loss in much less time.
Validation loss in nats per token after 352 LoRA updates. The
last two columns give cumulative update time and its increase
over $F$ in seconds, excluding evaluation. Differences use
unrounded times.}
\label{tab:adapter-test}
\end{table}

On this order both $D_3$ and $M$ outperformed $F$ on all
512 blocks. The paired mean differences (95\% intervals)
were $-0.06006$ $[-0.06285,-0.05753]$ for $D_3-F$,
$0.05958$ $[0.05689,0.06249]$ for $F-M$, and
$-0.00048$ $[-0.00077,-0.00019]$ for $D_3-M$.
We resampled 32 groups of 16 consecutive blocks 10,000
times. Two-sided sign randomization over the same groups
gave $p<0.0002$ for both comparisons with $F$ and
$p=0.0026$ for $D_3-M$ (10,000 draws). These intervals
and tests describe variation across text for the three
trained adapters, conditional on this single data order.

\clearpage
\subsection{Eight new data orders at matched time}
\label{app:adapter-confirm}

We kept the selected rates, initialization and model split
fixed. With the same rank-eight query and value adapters,
we rotated the order of the three configurations across
eight new training orders (740101--740108). None entered
learning-rate selection. For all endpoints we used FP32
Math on the same 256 blocks, the even indices starting at
zero in the earlier 512-block panel. With zero adapter
output, the base model scored 1.48205 nats per token.

\noindent\emph{Timing.}
On a separate order we timed 12 updates per configuration
in forward and reverse order at $10^{-4}$. Taking the
median over the last eight updates and then over the two
passes gave 0.671, 0.726 and 1.240 seconds for $F$, $D_3$
and $M$. Before validation we fixed the update budget at
236.11 seconds and the counts in Table~\ref{tab:adapter-orders}
using unrounded times in Eq.~\eqref{eq:budget}. We evaluated
$D_3$ and $M$ at those counts and continued the same runs to
352 updates. All 24 runs reached that endpoint.

\begin{table}[!ht]
\centering\footnotesize
\setlength{\tabcolsep}{1.5pt}
\begin{tabular*}{\linewidth}{@{\extracolsep{\fill}}lrrrrr@{}}
\toprule
& \multicolumn{3}{c}{Matched time} & \multicolumn{2}{c}{352 updates}\\
\cmidrule(lr){2-4}\cmidrule(l){5-6}
Order & $F$ & $D_3$ & $M$ & $D_3$ & $M$\\
Updates & 352 & 325 & 190 & 352 & 352\\
\midrule
1 & 1.23944 & 1.15237 & 1.16071 & 1.15233 & 1.15287 \\
2 & 1.27468 & 1.15279 & 1.16121 & 1.15288 & 1.15215 \\
3 & 1.23764 & 1.15190 & 1.16147 & 1.15010 & 1.15005 \\
4 & 1.24587 & 1.15171 & 1.16514 & 1.15057 & 1.15013 \\
5 & 1.23799 & 1.15175 & 1.16229 & 1.15181 & 1.15242 \\
6 & 1.24345 & 1.15267 & 1.16209 & 1.15144 & 1.15115 \\
7 & 1.22494 & 1.15377 & 1.16204 & 1.15063 & 1.15034 \\
8 & 1.23963 & 1.15246 & 1.16016 & 1.15031 & 1.15125 \\
\bottomrule
\end{tabular*}
\caption{On eight new orders, $D_3$ and $M$ finished
within 0.001 nats per token at 352 updates. At matched time
$D_3$ won all eight. Each row pairs the same training order
across configurations. Both comparisons use the same $F$ loss.}
\label{tab:adapter-orders}
\end{table}

\newpage
\noindent\emph{What the missed updates cost.}
Table~\ref{tab:adapter-cost} compares each run with itself.
Continuing $M$ for 162 updates lowered loss on every order.
The last 27 updates of $D_3$ had a smaller effect on every
order, and on two they slightly raised loss.

\begin{table}[!ht]
\centering\footnotesize
\setlength{\tabcolsep}{1.5pt}
\begin{tabular*}{\linewidth}{@{\extracolsep{\fill}}lrrrrr@{}}
\toprule
& \multicolumn{3}{c}{Update time (s)} & \multicolumn{2}{c}{Cost in loss}\\
\cmidrule(lr){2-4}\cmidrule(l){5-6}
Order & $F$ & $D_3$ & $M$ & $D_3$ & $M$\\
\midrule
1 & 238.49 & 237.36 & 237.30 & 0.00004 & 0.00784 \\
2 & 238.04 & 237.13 & 237.19 & $-$0.00009 & 0.00907 \\
3 & 237.55 & 237.27 & 237.13 & 0.00180 & 0.01142 \\
4 & 237.65 & 237.41 & 237.35 & 0.00113 & 0.01501 \\
5 & 237.69 & 237.03 & 236.99 & $-$0.00006 & 0.00986 \\
6 & 237.99 & 236.91 & 237.07 & 0.00123 & 0.01095 \\
7 & 237.61 & 237.14 & 237.02 & 0.00315 & 0.01170 \\
8 & 238.41 & 236.97 & 237.30 & 0.00215 & 0.00891 \\
\bottomrule
\end{tabular*}
\caption{The last 162 updates of $M$ were worth
more than the last 27 of $D_3$ on every order.
Seconds exclude evaluation. Cost is $L_b(n_b)-L_b(352)$,
in nats per token. The cost for $F$ is zero by construction.}
\label{tab:adapter-cost}
\end{table}

Cumulative update times at the calibrated counts were
237.55--238.49 seconds for $F$, 236.91--237.41 for $D_3$
and 236.99--237.35 for $M$. Within each order $D_3$ used
less time than $F$ and came within 0.33 seconds of $M$.
The median cost of fewer updates in Eq.~\eqref{eq:gain}
was 0.00118 nats per token for $D_3$ and 0.01041 for $M$.

\begin{table}[!ht]
\centering\footnotesize
\setlength{\tabcolsep}{1.5pt}
\begin{tabular*}{\linewidth}{@{\extracolsep{\fill}}lrrr@{}}
\toprule
Contrast & Median & Interval & $p$ \\
\midrule
\multicolumn{4}{@{}l}{352 updates}\\
$F-D_3$ & $0.08843$ & $[0.07432,0.12180]$ & .0078 \\
$M-D_3$ & $-0.00017$ & $[-0.00073,0.00094]$ & .7266 \\
$F-M$ & $0.08799$ & $[0.07460,0.12253]$ & .0078 \\
\midrule
\multicolumn{4}{@{}l}{Matched update time}\\
$F-D_3$ & $0.08712$ & $[0.07117,0.12189]$ & .0078 \\
$M-D_3$ & $0.00893$ & $[0.00770,0.01343]$ & .0078 \\
$F-M$ & $0.07910$ & $[0.06290,0.11346]$ & .0078 \\
\bottomrule
\end{tabular*}
\caption{Paired LoRA loss differences on Phi-2.
Positive values favor the second configuration. As in
Appendix~\ref{app:timing}, we report the full range of
eight paired differences as a 99.22\% pointwise interval
for the median, with unadjusted two-sided sign tests.}
\label{tab:adapter-contrasts}
\end{table}

We specified the two matched-time contrasts against $D_3$
as primary. Both favored $D_3$ on every order (Holm-adjusted
$p=0.015625$ for each; Table~\ref{tab:adapter-contrasts}).
At equal updates, $M$ led $D_3$ on five orders and trailed
it on three. At matched time, even the smallest paired
advantage for $D_3$ over $M$ (0.00770) exceeded the largest
absolute difference at equal updates (0.00094) by a factor
of eight.

\end{document}